\documentclass[onecolumn,nologo]{auraworld}

\primarylogo{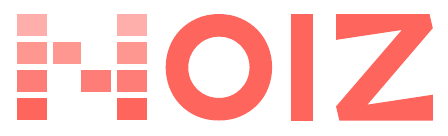}

\partnerlogos{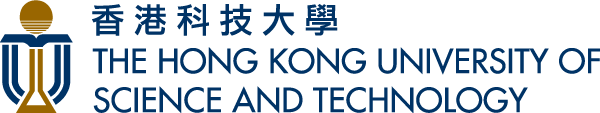=23.5pt}

\newcommand{\modelname}{AuraWorld}

\definecolor{frontgray}{HTML}{F1F2F3}
\definecolor{frontdark}{HTML}{4B4B4B}
\definecolor{settinggreen}{RGB}{220,239,226}

\hypersetup{%
  hidelinks,
  pdftitle={AuraWorld: An Agent Harness for Self-Evolving Code to World},
  pdfauthor={Yaqi Zhao, Zeyue Tian, Lin Wang, Mingzhe Zheng, Mengtian Li,
    Weijia Chen, Ziyu Wan, Qifeng Chen, Hongyu Liu}
}

\title{\modelname{}: An Agent Harness for Self-Evolving Code to World}
\author{%
  \textbf{Yaqi~Zhao\textsuperscript{1}, Zeyue~Tian\textsuperscript{1,2$\ddagger$},
  Lin~Wang\textsuperscript{2}, Mingzhe~Zheng\textsuperscript{1},
  Mengtian~Li\textsuperscript{3},\\
  Weijia~Chen\textsuperscript{2}, Ziyu~Wan\textsuperscript{ },
  Qifeng~Chen\textsuperscript{1$\dagger$}, Hongyu~Liu\textsuperscript{1,2$\dagger$}}%
}
\affiliations{\textsuperscript{1}The Hong Kong University of Science and Technology\quad \textsuperscript{2}Noiz AI\\\textsuperscript{3}Shanghai Film Academy, Shanghai University}
\contributions{\textbf{Project Page:} \href{https://auraworld-project.github.io/}{\textcolor{helixprimary}{\texttt{https://auraworld-project.github.io/}}}}
\abstract{In code-driven world models, coding agents author a world as an executable program whose coarse proxy videos guide a video diffusion model toward realistic observations. As the creator of this world, the agent should be responsible for observing it, revising it, and making it increasingly realistic and faithful to its intended design. We introduce \textbf{\modelname{}}, an agent harness for self-evolving code world models in which agents leverage their coding and review capabilities to continually improve the video diffusion model that renders code-defined worlds. Specifically, placing the agent at the center of world creation, our harness optimizes a dedicated renderer for each world so that the renderer adapts to the agent's imagination. Starting from a single reference image, agents first build an executable world with validated task proxies, then train a lightweight world-specific adapter over iterative rounds. In each round, the current renderer generates proxy–video pairs, which agents review and repair to curate training data. By tackling increasingly challenging tasks guided by diagnosed weaknesses in each round, the renderer progressively realizes the world as the agent envisions it. Extensive evaluations show that \modelname{} consistently outperforms existing code-driven and interactive video world models in control fidelity, world consistency, and overall quality.
}

\begin{document}
\maketitle
\begingroup
  \renewcommand{\thefootnote}{\fnsymbol{footnote}}
  \footnotetext[2]{Corresponding authors.}
  \footnotetext[3]{Project lead.}
\endgroup
\setcounter{footnote}{0}

\begin{figure}[H]
    \centering
    \includegraphics[width=\linewidth]{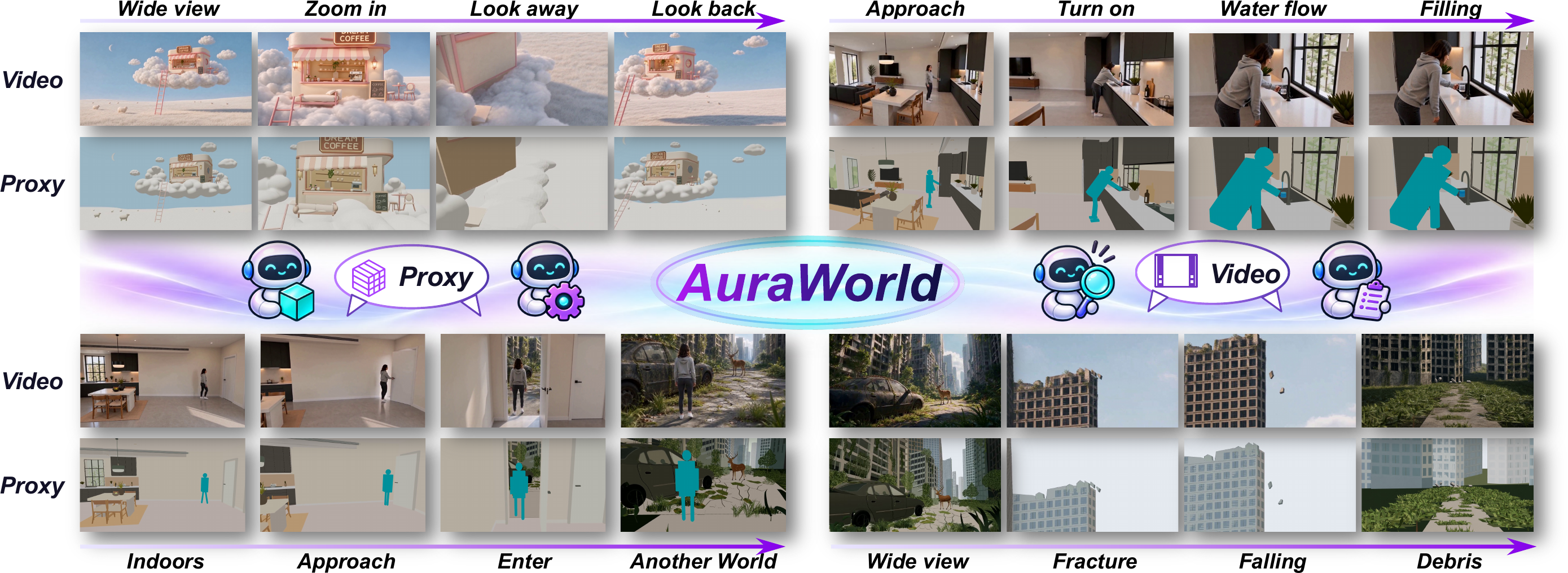}
    \caption{\textbf{World generation results of \modelname{} across four cases.}
\textbf{Camera exploration} (top left): the camera zooms into the caf\'e, moves away, and returns.
\textbf{Object interaction} (top right): a woman fills a glass at the sink.
\textbf{World transition} (bottom left): a woman opens a door and walks from the kitchen into an overgrown city.
\textbf{Physical dynamics} (bottom right): building fragments fall and settle on the ground.
Videos follow code proxies in viewpoint, layout, and event progression. Purple arrows indicate time.}
    \label{fig:teaser}
\end{figure}
\clearpage

\justifying
\section{Introduction}
\label{sec:introduction}

World models simulate how environments evolve in response to actions and events~\citep{worldmodels2018}. Empowered by high-fidelity visual synthesis, video generation models~\citep{sora2024,minimaxh3_2026,seedance2_2026,wan2025,cosmos2025} have recently emerged as a leading paradigm for world modeling, giving rise to interactive video world models~\citep{genie3_2025,lingbotworld2_2026,matrixgame2_2025,worldplay2025,yume2026}. Trained on large-scale gameplay and real-world videos, these systems predict future frames conditioned on past observations and user inputs, enabling real-time navigation, long-horizon rollouts, and action- or text-driven exploration. Fundamentally, however, these approaches remain pure video generators: they lack an explicit understanding of the underlying world and fail to directly model its governing rules~\citep{physlaw2025}.

Code-driven world models address this limitation by formulating the world and its rules as an executable program, typically authored by a coding agent~\citep{cwm2026,programmable2026,cvm2026,edenlive2026}. Executing this program dictates world evolution, while rendering its states yields a coarse proxy video that guides a video generator to synthesize realistic observations. Because these rules are executed rather than inferred, they hold reliably across unseen scenarios, with camera and entity motion following the program frame by frame. Yet what users ultimately observe is produced by the video model rather than the code itself. Even with a correct program, the synthesized video may alter materials, distort object scales, or introduce structures absent from the proxy (\cref{fig:main-comparison}).

\begin{wrapfigure}{r}{0.54\linewidth}
    \centering
    \captionsetup{font=footnotesize,justification=raggedright,singlelinecheck=false}
    \includegraphics[width=\linewidth]{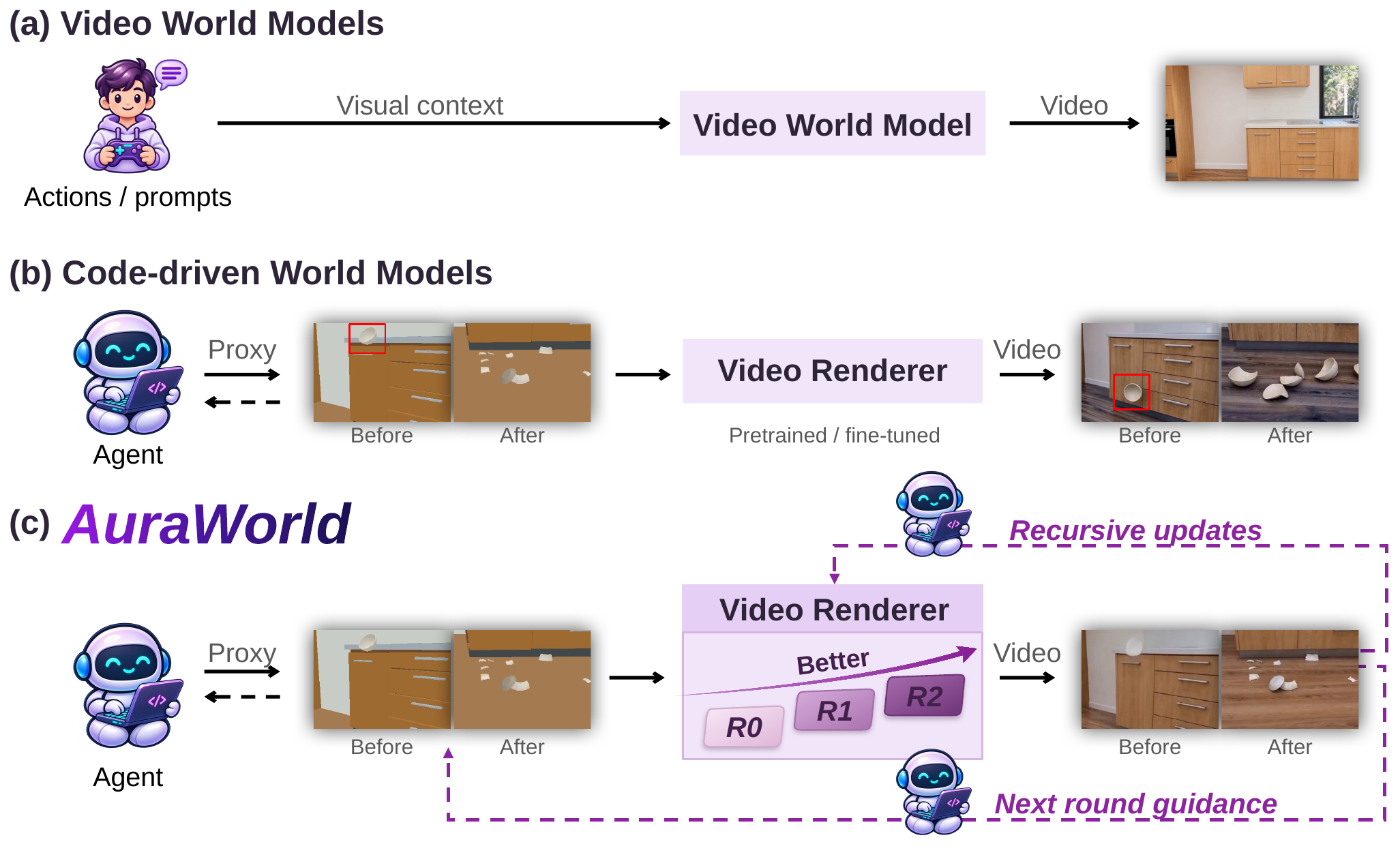}
    \caption{\textbf{World modeling frameworks.}
    (a) Video world models map visual context and actions to video.
    (b)~Code-driven world models render videos from executable proxies.
    (c) Our proposed \modelname{} uses reviewed videos to adapt each world's renderer and guide subsequent tasks.}
    \label{fig:motivation}
    \vspace{-0.2em}
\end{wrapfigure}

To understand why these rendering failures persist, we trace the full pipeline of recent code-driven world models, from the agent's program to the final video. In these pipelines, the agent's self-correction loop is confined to revising the program and proxy~\citep{cwm2026,cvm2026}, leaving the downstream video renderer outside this process (\cref{fig:motivation}(b)). Consequently, the agent never observes whether the rendered video follows the proxy or matches its intended design.
As the world builder, the agent only specifies a coarse proxy in code, while remaining unable to inspect or refine the rendering users ultimately experience, much like a painter sketching a composition without ever seeing or retouching the finished canvas. We argue that a faithful code-to-real transformation requires placing the video model inside the agent's feedback loop, allowing the agent to observe the rendered videos, improve the renderer accordingly, and align the final output with its own vision of the world (\cref{fig:motivation}(c)).

In this paper, we introduce \textbf{\modelname{}} (\cref{fig:teaser}), an agent harness that places the video renderer inside the agent's feedback loop, iteratively optimizing a dedicated renderer for each world from a single reference image.
\modelname{} operates through a three-stage self-evolving workflow.
 First, coding agents construct an executable world from the input image and compile validated proxy videos across tasks spanning exploration, motion, occlusion, interaction, and physical events.
Within each round, the current renderer synthesizes candidate videos from these proxies, while a Reviewer and a Proposer agent inspect the outputs and iteratively repair generation conditions whenever a candidate falls short.
Across rounds, verified proxy--video pairs train a lightweight, world-specific LoRA adapter~\citep{lora2022} on the shared backbone. The updated renderer then drives next-round data synthesis and training, while diagnosed weaknesses and progressive difficulty steer subsequent task planning. Over successive rounds, this loop gradually aligns the renderer with the agent's vision of the world.

To validate this self-evolving paradigm, we instantiate \modelname{} on MiniMax-H3~\citep{minimaxh3_2026}, a state-of-the-art video generation backbone, and evaluate it across three code-defined worlds against code-driven and interactive video world models. \modelname{} consistently achieves the highest overall score, more faithfully preserving scene layouts, physical dynamics, and subject identities (\cref{fig:main-comparison}).

\section{Related Work}
\label{sec:related_work}
\paragraph{Video world models.}
Video generation is a primary paradigm for simulating environment dynamics under actions~\cite{worldmodels2018,sora2024}. Early works simulate real-time gameplay~\cite{gamengen2025}, learn real-world simulators~\cite{unisim2024}, or infer latent actions from videos~\cite{genie2024}. Recent systems scale to real-time, long-horizon open-domain exploration~\cite{genie3_2025,matrixgame2_2025,worldplay2025,yume2026,lingbotworld2_2026,helixworld2026}, alongside generators conditioned on camera trajectories~\cite{cameractrl2024}, motion tracks~\cite{motionprompting2025}, or 3D tracking~\cite{das2025}. Yet with states implicit in frames, these models often violate physical laws in unseen scenarios~\cite{physlaw2025}. Closer to our work, Personalized World Models~\cite{personalized2026} adapt a pretrained model to a scene via online RL on a reference video. \modelname{} similarly specializes a shared backbone per world via a lightweight adapter~\cite{lora2022}, but trains on agent-verified proxy--video pairs from an executable world rather than recorded footage.

\paragraph{Code-driven world models.}
Code-driven world models formulate states and rules as executable programs. For planning, prior works synthesize programmatic transition functions~\cite{worldcoder2024,gifmcts2024,poeworld2025} or translate game trajectories into Python models for tree search~\cite{cwmggp2026}. For visual generation, programs script Blender physics~\cite{gpt4motion2024}, build 3D scenes~\cite{scenecraft2024}, or render guiding draft videos~\cite{videocoder2026}. Recent frameworks pair persistent executable worlds with video renderers by conditioning on programmed proxies and controls~\cite{cvm2026,cwm2026,programmable2026}, evolving worlds via multi-agent or recursive programs~\cite{coder2026,rcwm2026}, coupling simulators with real-time neural renderers~\cite{matrixgame4_2026,agentgarten2026}, or rendering interactive worlds from references~\cite{edenlive2026}. Yet their agents revise only programs and proxies while a single renderer, frozen or trained once, serves all worlds. \modelname{} instead integrates the renderer into the feedback loop to adapt a dedicated renderer for each world.

\paragraph{Agent harnesses.}
Agent harnesses manage context, state, tools, and feedback around models~\cite{metaharness2026,videoharness2026}, enabling coding agents to edit files, run code, and react to execution results~\cite{sweagent2024,openhands2025,claudecode2025,codex2025}. Self-improving harnesses use feedback to retain verbal reflections~\cite{reflexion2023}, evolve programs~\cite{alphaevolve2025}, modify agent code~\cite{dgm2025}, or optimize the harness itself~\cite{metaharness2026}, yet leave model weights fixed. In video generation, feedback loops refine test-time prompts via critique~\cite{vista2026} or curate training videos for general skills like embodied planning and physical plausibility~\cite{videoagent2025,physloop2026,physislang2026}, while related loops couple world model updates with navigation, game design, and discovery~\cite{riwanav2026,awomo2026,rsianything2026}. \modelname{} centers the harness on an executable world, where agents generate and verify pairs to train a dedicated renderer driving later data synthesis.

\section{Method}
\label{sec:method}

\begin{figure*}[t]
\centering
\includegraphics[width=\linewidth]{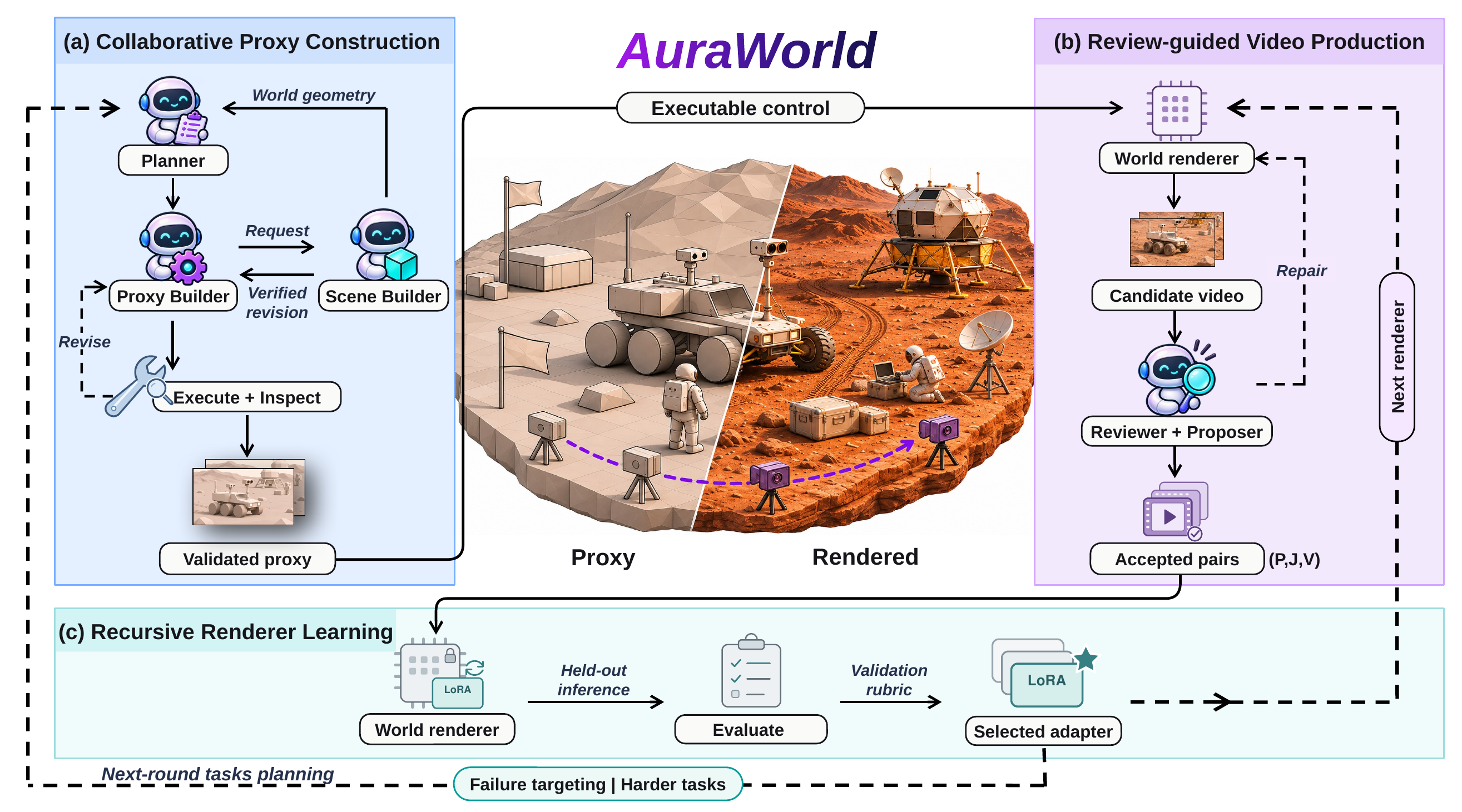}
\caption{\textbf{Overview of our pipeline.}
(a) The Scene Builder constructs an executable world from the reference image. The Planner specifies tasks, and the Proxy Builder realizes their controls in collaboration with the Scene Builder, which supplies missing scene capabilities under harness checks.
(b) The Reviewer and Proposer guide candidate regeneration by repairing generation conditions.
(c) New and earlier accepted examples train a world-specific LoRA adapter on a frozen backbone. From the second round onward, LoRA training is initialized from the previous round's selected adapter. Evaluation on a held-out validation set selects the adapter for next-round production, while failure targeting and harder tasks guide new proxy construction.}
\label{fig:pipeline}
\end{figure*}

\cref{fig:pipeline} illustrates \modelname{}, an agent harness that transforms a reference image $I_w$ into an executable world $w$ paired with a dedicated video renderer. Integrating this renderer into the feedback loop enables agents to inspect synthesized outputs and progressively adapt the model toward their intended world design.
\textit{First}, agents construct the world and plan tasks within it, which the harness executes to yield validated proxy videos (\cref{sec:method:world}). \textit{Second}, conditioned on these proxies, the current renderer synthesizes candidate videos. Agents then review each candidate against its proxy, repairing generation conditions when it fails review while retaining verified candidates as proxy--video training pairs (\cref{sec:method:production}). \textit{Third}, these pairs are used to train a dedicated adapter for each world on the frozen video backbone. In the subsequent round, the updated renderer generates new candidates for newly planned tasks that target its remaining failure modes or introduce harder behaviors (\cref{sec:method:training}). After successive rounds, the world program and the adapted renderer jointly synthesize videos for unseen action sequences (\cref{sec:method:inference}).

\subsection{Proxy Construction}
\label{sec:method:world}
Proxy construction transforms the reference image $I_w$ into an executable world $w$ alongside validated proxy videos for planned tasks. Three specialized agents participate in this stage, namely the Scene Builder, the Planner, and the Proxy Builder. The harness executes routine operations programmatically and invokes an agent only when necessary.

\paragraph{Constructing the world.}
The world $w$ is represented as a Three.js scene program incorporating collision geometry, joints for movable parts, and camera bounds. Time-varying quantities modulated by a task, such as camera pose or the opening angle of a cabinet door, are termed \emph{controls}. To construct $w$, the Scene Builder estimates spatial layout, object placement, and scale from $I_w$. It then compares rendered previews against $I_w$ and inspects auxiliary viewpoints to refine geometry hidden in the reference view. Task construction proceeds once the world passes both harness checks and an independent review.

\paragraph{Planning executable tasks.}
Each plan specifies the participating entities, their intended actions, the camera trajectory, and the expected outcome. Plans span five categories comprising exploration, motion, occlusion, interaction, and physical events. The harness programmatically samples routine exploration and navigation plans while verifying their geometry, visibility, and duplication (\emph{procedural planning}). The Planner authors the remaining plans, such as complex interactions and physical events, and intervenes whenever sampling fails.

\paragraph{Building proxy videos.}
The harness subsequently translates each plan into an executable task $c$. When a plan relies solely on existing world controls, such as a camera trajectory within the bounds, the harness compiles it directly (\emph{direct compilation}). Otherwise, the Proxy Builder implements the required behavior, such as a ball rolling off a table, and calibrates its placement, timing, and motion until it executes properly and is visible in preview frames. If the world lacks the requisite geometry or controls, the Proxy Builder requests an extension from the Scene Builder. Once validated by harness checks, the extension can be reused across subsequent tasks (\emph{capability reuse}). Only tasks passing all checks within a revision budget advance to video production.

Let $w_c$ denote the world for task $c$, which augments $w$ with all extensions accepted so far and any objects introduced solely for $c$. The harness executes $c$ in $w_c$ to obtain $(S_c,P_c)=\operatorname{Execute}(w_c,c)$. Here, $S_c$ records the camera trajectory and the temporal states of all objects and movable parts, including those outside the camera view, whereas the proxy video $P_c$ renders these states using coarse geometry along the camera trajectory. Conditioned on $P_c$, the renderer synthesizes candidate videos, and the Reviewer leverages $S_c$ to verify whether they faithfully reproduce the intended motion and events (\cref{sec:method:production}).

\subsection{Video Production}
\label{sec:method:production}
While a validated proxy constrains the camera trajectory and events, the renderer may still omit scene structures or depict interactions with incorrect timing. Video production therefore executes a loop of up to three attempts per task, where the renderer synthesizes a candidate video, the Reviewer evaluates it, and the Proposer and harness repair generation conditions for the next attempt. Both the proxy and renderer weights remain fixed throughout this loop, and only candidates passing review are admitted to training.

\paragraph{Generating and reviewing candidates.}
Let $G_{\theta_0,\Delta}$ denote the renderer parameterized by frozen backbone weights $\theta_0$ and adapter weights $\Delta$, where $\Delta=0$ corresponds to the base model. For task $c$, subject reference images $J_c$ specify the appearance of newly introduced participants, such as people, animals, or objects. Whenever a plan introduces such a participant, an image generator synthesizes its reference image from the planned description. At attempt $k$, the renderer additionally receives a text prompt $q_{c,k}$, initialized from the task specification, alongside an appearance reference set $\mathcal I_{c,k}$ initialized solely with the world reference $\mathcal I_{c,1}=\{I_w\}$. Each production run iterates
\begin{equation}
\begin{aligned}
\widehat V_{c,k} &= G_{\theta_0,\Delta}(P_c,J_c,\mathcal I_{c,k},q_{c,k}),\\
f_{c,k} &= R(\widehat V_{c,k},P_c,S_c,I_w,J_c),\\
(q_{c,k+1},\mathcal I_{c,k+1}) &= \operatorname{Repair}(f_{c,k},q_{c,k},\mathcal I_{c,k})
\end{aligned}
\label{eq:production}
\end{equation}
for $k=1,2,3$ until a candidate video passes review. The Reviewer $R$ evaluates scene structure and dynamics against $P_c$ and $S_c$, as well as visual appearance and subject identity against $I_w$ and $J_c$, assessing each aspect under the criteria specified in its prompt (\cref{sec:appendix:reviewer}). The resulting feedback $f_{c,k}$ comprises an acceptance decision and a list of localized defects, each identifying the failed criterion, the affected frames, and the corresponding spatial region when applicable. Upon a failed review, $\operatorname{Repair}$ updates the prompt and visual references as detailed below.

\paragraph{Repairing generation conditions.}
When a candidate fails review, the Proposer translates $f_{c,k}$ into corrective instructions appended to $q_{c,k}$ to form $q_{c,k+1}$. Guided by the diagnosed defects, the harness also applies targeted repairs (\emph{defect-guided repair}). For visible appearance or structural defects, such as a missing sink, the image generator synthesizes repair images conditioned on the affected proxy view, $I_w$, and $J_c$ following the Proposer's instructions. A separate image reviewer, distinct from the video Reviewer, verifies each repair image, and approved images are added to $\mathcal I_{c,k+1}$. Subsequent tasks within the same world reuse these approved images whenever states and views match (\emph{repair image reuse}). For temporal defects, such as a rapid turn that the renderer fails to track, the next attempt expands the same proxy trajectory across more frames to reduce per-frame motion, and subsequently resamples the synthesized video back to the task duration. If no candidate passes within three attempts, the run terminates without yielding a training example.

Once a candidate passes review, it is accepted as $V_c$ to form the training tuple $(P_c,J_c,V_c)$. Notably, the prompt and the references in $\mathcal I_{c,k}$ assist only during production, whereas both training and inference condition the renderer solely on $P_c$ and $J_c$ (\cref{sec:method:training,sec:method:inference}). Consequently, the adapter learns to synthesize the accepted videos without relying on the auxiliary guidance used during production.

\begin{figure*}[t]
    \centering
    \includegraphics[width=\textwidth]{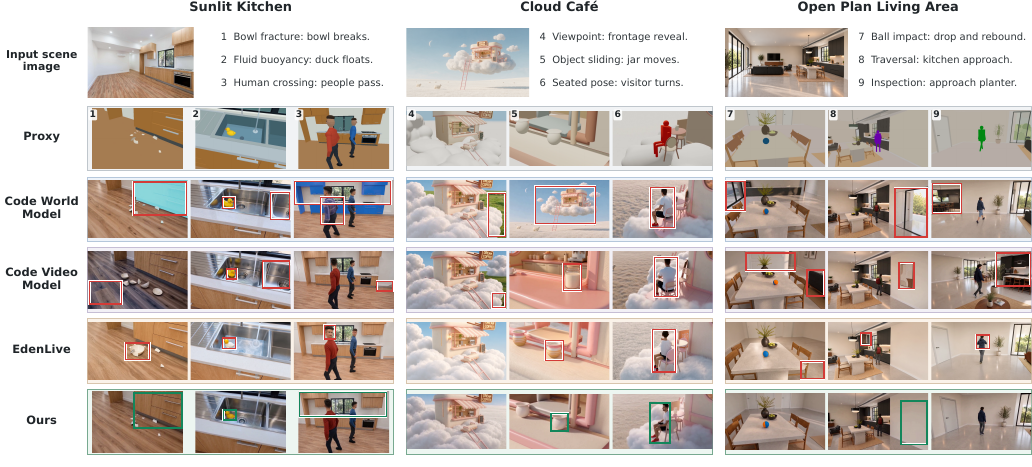}
    \caption{\textbf{Preserving scene structure during movement and interaction.}
    Each input scene image is paired with descriptions of three numbered tasks. Categories and actions are combined in the task descriptions; numbers inside the proxy frames identify the corresponding columns. Each column compares one case at matched task progress, with proxies above model outputs. Red boxes highlight deviations in layout, appearance, or actions, while green boxes mark the same regions in our videos.}
    \label{fig:main-comparison}
\end{figure*}

\subsection{Recursive Renderer Learning}
\label{sec:method:training}
Renderer learning proceeds in a recursive loop across rounds $r=1,2,\ldots$. Each round first executes video production (\cref{sec:method:production}) with the current renderer on its validated proxies, collecting accepted videos as new training pairs. Together with training data from prior rounds, these pairs are used to train the LoRA adapter of the dedicated renderer, and the checkpoint performing best on a validation set is selected. Finally, the Planner designs tasks for the subsequent round. Following proxy construction (\cref{sec:method:world}), video production with the selected adapter converts these tasks into the next set of training pairs. Round~1 initializes this process from the tasks planned in \cref{sec:method:world}, using the base model as the initial renderer.

\paragraph{Updating the dedicated renderer.}
Let $\mathcal N_w^{(r)}$ denote the new training pairs $(P_c,J_c,V_c)$ accepted by video production in round $r$. To retain supervision from prior rounds, we sample a replay set $\mathcal H_w^{(r)}$ from the preceding training set $\mathcal D_w^{(r-1)}$, stratified by task category with one replayed pair per two new pairs. Starting from $\Delta_w^{(r-1)}$, we train on $\mathcal D_w^{(r)}=\mathcal N_w^{(r)}\cup\mathcal H_w^{(r)}$ by solving
\begin{equation}
\min_{\Delta}\ \frac{1}{|\mathcal D_w^{(r)}|}\sum_{(P,J,V)\in\mathcal D_w^{(r)}}\ell(\Delta;\,V\mid P,J),
\label{eq:adapter-training}
\end{equation}
where $\ell$ denotes the original backbone loss for synthesizing $V$ conditioned on $P$ and $J$. Round~1 starts from $\Delta_w^{(0)}=0$ without replay. After training, we evaluate saved checkpoints on a disjoint validation set under the rubric in \cref{sec:appendix:internal-scoring} and retain the best one as $\Delta_w^{(r)}$, which drives video production and initializes training in round~$r+1$.

\paragraph{Planning tasks for the next round.}
\label{sec:method:recursion}
Given $\Delta_w^{(r)}$, the Planner designs tasks for the next round along two routes. For \emph{failure targeting}, the renderer equipped with $\Delta_w^{(r)}$ regenerates videos for tasks in $\mathcal D_w^{(r)}$ from their proxies and subject references, which the same rubric scores to identify low-scoring tasks and their defects. The Planner then proposes variants that retain the behavior the renderer failed to reproduce while varying its execution or viewpoint, such as action arrangement or camera trajectory. For \emph{harder tasks}, the Planner extends behaviors in $\mathcal D_w^{(r)}$ with additional action stages or interactions. These regenerated videos serve strictly for diagnosis without entering training or affecting checkpoint selection. In round~$r+1$, tasks from both routes undergo proxy construction (\cref{sec:method:world}) and video production (\cref{sec:method:production}) to yield $\mathcal N_w^{(r+1)}$.

\subsection{Inference}
\label{sec:method:inference}
After successive rounds of training and validation, we obtain a dedicated renderer for each world. At inference, the Planner translates an input request into a plan for an unseen task, which the harness converts into an executable task $c$ via proxy construction (\cref{sec:method:world}). During execution, the world program maintains states of objects and movable parts regardless of camera visibility, recording them in $S_c$ to render proxy video $P_c$ along the specified camera trajectory (see \cref{sec:appendix:state-execution} for state representation and execution details). With the selected adapter fixed, the renderer synthesizes the corresponding video conditioned on $P_c$ and subject reference images $J_c$. Unless supplied by the user, the image generator produces $J_c$ from the plan as in production.

\section{Experiments}
\label{sec:experiments}

To provide a comprehensive assessment of \modelname{}, we evaluate both controllable world rendering quality and agent harness efficiency across three diverse worlds. We first detail our implementation, baselines, and evaluation protocol in \cref{sec:experiments:setup}, and then present quantitative and qualitative comparisons against existing code-driven and interactive video world models in \cref{sec:experiments:main}. Finally, \cref{sec:experiments:ablations} ablates how recursive updates, task planning, and harness mechanisms contribute to renderer adaptation and cost efficiency.

\begin{table*}[t]
\centering
\caption{\textbf{Quantitative comparison on the full test set.} Scores are averaged across all three worlds for the four code-driven world models. Revisit scores are conditional on observed returns. Higher is better, with best results in \textbf{bold}.}
\label{tab:main-results}
\scriptsize
\setlength{\tabcolsep}{0.7pt}
\renewcommand{\arraystretch}{1.22}
\definecolor{judgeblue}{RGB}{235,242,250}
\definecolor{judgegreen}{RGB}{235,246,239}
\definecolor{judgepeach}{RGB}{252,241,231}
\begin{tabularx}{\textwidth}{@{}p{67pt}@{\hspace{3pt}}>{\hsize=0.95\hsize\linewidth=\hsize\raggedleft\arraybackslash\columncolor{judgeblue}}X>{\hsize=1.36\hsize\linewidth=\hsize\raggedleft\arraybackslash\columncolor{judgeblue}}X>{\hsize=0.85\hsize\linewidth=\hsize\raggedleft\arraybackslash\columncolor{judgeblue}}X>{\hsize=0.99\hsize\linewidth=\hsize\raggedleft\arraybackslash\columncolor{judgeblue}}X>{\hsize=0.85\hsize\linewidth=\hsize\raggedleft\arraybackslash\columncolor{judgeblue}}X!{\hspace{3pt}}>{\hsize=0.95\hsize\linewidth=\hsize\raggedleft\arraybackslash\columncolor{judgegreen}}X>{\hsize=1.36\hsize\linewidth=\hsize\raggedleft\arraybackslash\columncolor{judgegreen}}X>{\hsize=0.85\hsize\linewidth=\hsize\raggedleft\arraybackslash\columncolor{judgegreen}}X>{\hsize=0.99\hsize\linewidth=\hsize\raggedleft\arraybackslash\columncolor{judgegreen}}X>{\hsize=0.85\hsize\linewidth=\hsize\raggedleft\arraybackslash\columncolor{judgegreen}}X!{\hspace{3pt}}>{\hsize=0.95\hsize\linewidth=\hsize\raggedleft\arraybackslash\columncolor{judgepeach}}X>{\hsize=1.36\hsize\linewidth=\hsize\raggedleft\arraybackslash\columncolor{judgepeach}}X>{\hsize=0.85\hsize\linewidth=\hsize\raggedleft\arraybackslash\columncolor{judgepeach}}X>{\hsize=0.99\hsize\linewidth=\hsize\raggedleft\arraybackslash\columncolor{judgepeach}}X>{\hsize=0.85\hsize\linewidth=\hsize\raggedleft\arraybackslash\columncolor{judgepeach}}X@{}}
\toprule
 & \multicolumn{5}{c}{\cellcolor{judgeblue}GPT-5.6 Sol} & \multicolumn{5}{c}{\cellcolor{judgegreen}GPT-6.1 Sol} & \multicolumn{5}{c}{\cellcolor{judgepeach}Claude Opus 5.5} \\
Method & \shortstack{Control} & \shortstack{Appearance} & \shortstack{Quality} & \shortstack{Revisit} & \shortstack{Overall} & \shortstack{Control} & \shortstack{Appearance} & \shortstack{Quality} & \shortstack{Revisit} & \shortstack{Overall} & \shortstack{Control} & \shortstack{Appearance} & \shortstack{Quality} & \shortstack{Revisit} & \shortstack{Overall} \\
\midrule
Code World Model & 80.88 & 85.67 & 78.65 & 97.92 & 84.80 & 79.88 & 87.00 & 84.48 & 97.06 & 85.66 & 81.90 & 83.17 & 75.93 & \textbf{91.62} & 82.90 \\
Code Video Model & 71.63 & 82.00 & \textbf{83.62} & 95.08 & 80.79 & 66.30 & 85.83 & \textbf{87.35} & 94.54 & 80.06 & 78.93 & \textbf{85.83} & \textbf{78.43} & 88.55 & 82.14 \\
EdenLive & 86.43 & 87.17 & 79.23 & 93.17 & 86.48 & 87.14 & 91.00 & 83.58 & 87.21 & 87.21 & 82.72 & 82.00 & 74.98 & 88.41 & 82.17 \\
\modelname{} (ours) & \textbf{93.20} & \textbf{90.00} & 80.00 & \textbf{99.48} & \textbf{91.18} & \textbf{92.32} & \textbf{94.33} & 84.95 & \textbf{97.85} & \textbf{92.35} & \textbf{86.71} & 85.17 & 77.05 & 91.30 & \textbf{85.39} \\
\bottomrule
\end{tabularx}
\end{table*}

\begin{table*}[t]
\centering
\caption{\textbf{Quantitative comparison on the camera subset.} Results are averaged over the 30 selected cases to include interactive video world models. Higher is better, with best results (including ties) in \textbf{bold}.}
\label{tab:camera-results}
\scriptsize
\setlength{\tabcolsep}{0.7pt}
\renewcommand{\arraystretch}{1.22}
\definecolor{judgeblue}{RGB}{235,242,250}
\definecolor{judgegreen}{RGB}{235,246,239}
\definecolor{judgepeach}{RGB}{252,241,231}
\begin{tabularx}{\textwidth}{@{}p{67pt}@{\hspace{3pt}}>{\hsize=0.95\hsize\linewidth=\hsize\raggedleft\arraybackslash\columncolor{judgeblue}}X>{\hsize=1.36\hsize\linewidth=\hsize\raggedleft\arraybackslash\columncolor{judgeblue}}X>{\hsize=0.85\hsize\linewidth=\hsize\raggedleft\arraybackslash\columncolor{judgeblue}}X>{\hsize=0.99\hsize\linewidth=\hsize\raggedleft\arraybackslash\columncolor{judgeblue}}X>{\hsize=0.85\hsize\linewidth=\hsize\raggedleft\arraybackslash\columncolor{judgeblue}}X!{\hspace{3pt}}>{\hsize=0.95\hsize\linewidth=\hsize\raggedleft\arraybackslash\columncolor{judgegreen}}X>{\hsize=1.36\hsize\linewidth=\hsize\raggedleft\arraybackslash\columncolor{judgegreen}}X>{\hsize=0.85\hsize\linewidth=\hsize\raggedleft\arraybackslash\columncolor{judgegreen}}X>{\hsize=0.99\hsize\linewidth=\hsize\raggedleft\arraybackslash\columncolor{judgegreen}}X>{\hsize=0.85\hsize\linewidth=\hsize\raggedleft\arraybackslash\columncolor{judgegreen}}X!{\hspace{3pt}}>{\hsize=0.95\hsize\linewidth=\hsize\raggedleft\arraybackslash\columncolor{judgepeach}}X>{\hsize=1.36\hsize\linewidth=\hsize\raggedleft\arraybackslash\columncolor{judgepeach}}X>{\hsize=0.85\hsize\linewidth=\hsize\raggedleft\arraybackslash\columncolor{judgepeach}}X>{\hsize=0.99\hsize\linewidth=\hsize\raggedleft\arraybackslash\columncolor{judgepeach}}X>{\hsize=0.85\hsize\linewidth=\hsize\raggedleft\arraybackslash\columncolor{judgepeach}}X@{}}
\toprule
 & \multicolumn{5}{c}{\cellcolor{judgeblue}GPT-5.6 Sol} & \multicolumn{5}{c}{\cellcolor{judgegreen}GPT-6.1 Sol} & \multicolumn{5}{c}{\cellcolor{judgepeach}Claude Opus 5.5} \\
Method & \shortstack{Motion} & \shortstack{Appearance} & \shortstack{Quality} & \shortstack{Revisit} & \shortstack{Overall} & \shortstack{Motion} & \shortstack{Appearance} & \shortstack{Quality} & \shortstack{Revisit} & \shortstack{Overall} & \shortstack{Motion} & \shortstack{Appearance} & \shortstack{Quality} & \shortstack{Revisit} & \shortstack{Overall} \\
\midrule
Code World Model & \textbf{98.55} & 86.90 & 73.45 & \textbf{100.00} & 91.49 & 99.00 & 86.90 & 80.83 & \textbf{100.00} & 93.15 & 85.91 & 80.95 & 76.79 & 95.31 & 84.98 \\
Code Video Model & 91.79 & 83.33 & \textbf{84.40} & \textbf{100.00} & 90.26 & 93.81 & 85.71 & \textbf{86.55} & 94.64 & 90.91 & 87.79 & \textbf{84.52} & \textbf{80.36} & 95.31 & 87.15 \\
EdenLive & 98.09 & 85.71 & 75.48 & 92.19 & 89.91 & 99.37 & 83.33 & 79.76 & 89.06 & 90.18 & 90.27 & 80.95 & 78.10 & 90.63 & 86.04 \\
HelixWorld & 93.32 & 57.14 & 43.33 & 56.25 & 68.67 & 94.76 & 80.95 & 57.98 & 71.43 & 79.98 & 87.19 & 64.29 & 55.71 & 83.93 & 75.66 \\
LingBot-World 2.0 & 97.19 & 66.67 & 74.40 & 82.14 & 83.52 & 98.49 & 80.95 & 78.10 & 85.71 & 88.35 & 90.07 & 78.57 & 77.02 & 88.33 & 84.81 \\
\modelname{} (ours) & 98.02 & \textbf{94.05} & 80.95 & \textbf{100.00} & \textbf{94.21} & \textbf{99.38} & \textbf{97.62} & 80.36 & \textbf{100.00} & \textbf{95.35} & \textbf{91.47} & 83.33 & 78.57 & \textbf{96.88} & \textbf{88.34} \\
\bottomrule
\end{tabularx}
\end{table*}

\subsection{Experimental Setup}
\label{sec:experiments:setup}

\paragraph{Implementation details.}
The Scene Builder and Proxy Builder use GPT6-Astra xhigh, other agents use GPT-6.1~Sol medium, and GPT-Image-2 generates subject and repair images. World construction takes 0.5 to 2 hours depending on complexity, and building 200 proxies takes about 2 hours across 16 parallel workers. We adopt MiniMax-H3 (Base Ref2VA)~\cite{minimaxh3_2026}, matching proxy and video dimensions to its required resolution at 192 frames and 24 fps. Across two rounds ($r=1,2$), each run allows up to three attempts ($k\leq 3$) under fixed controls and weights, while unresolved Round~2 tasks fall back to pretrained H3 for up to three extra attempts. Generating 200 videos (30 sampling steps) takes about 56 GPU hours, with concurrent review overlapping most wall time. Per world, we freeze H3 and train a dedicated rank 128 LoRA~\cite{lora2022} adapter. Each round trains on 200 proxy and video pairs (\cref{sec:method:training}) for 10 epochs via AdamW (learning rate $10^{-4}$, about 9 hours on four NVIDIA H800 GPUs) and selects the best checkpoint on 20 disjoint validation proxies.

\paragraph{Baselines.}
We compare five baselines spanning code-driven world models and interactive video world models. Among code-driven world models, Code World Model~\cite{cwm2026} fine-tunes the same pretrained H3 backbone with LoRA using rendered depth and semantic proxies. EdenLive~\cite{edenlive2026} builds on a Wan~\cite{wan2025} backbone and Code Video Model~\cite{cvm2026} runs a frozen H3 backbone, with both models guided by the shared RGB proxy.
For interactive video world models, HelixWorld~\cite{helixworld2026} and LingBot-World 2.0~\cite{lingbotworld2_2026} generate videos from visual context, text prompts, and camera trajectories, without taking explicit world proxies.
Every model receives the same starting frame as its world reference, along with identical reference images $J_c$ for any newly introduced subjects. Code Video Model and \modelname{} treat this starting frame as a soft reference without fixing the first frame, whereas all other baselines fix it as the first frame.

\paragraph{Benchmark and metrics.}
We build our benchmark upon three diverse worlds spanning distinct layouts and visual styles: Sunlit Kitchen, Cloud Caf\'e, and Open Plan Living Area. For each world, we curate 50 deduplicated and manually verified unseen test cases covering camera motion, interactions, physical events, and revisits, remaining strictly disjoint from all training and validation tasks. On this full test set, we compare the four code-driven world models across four complementary metrics. First, \emph{Control Fidelity} measures agreement with the proxy in camera motion, scene structure, spatial relationships, and actions. Second, \emph{Appearance Fidelity} evaluates consistency with the world reference in materials, colors, lighting, and style. Third, \emph{Visual Quality} assesses image quality, temporal stability, and physical plausibility. Finally, \emph{Revisit Consistency} examines whether appearance, structure, and state match expectations upon an observed return to the target, with missed returns counted as control failures.

To include HelixWorld and LingBot-World 2.0 under a shared control interface without object-level proxies or dynamic zoom, we select a 30-case camera exploration subset featuring pure translation and rotation under a constant field of view (\cref{tab:camera-results}). On this subset, \emph{Camera Motion Fidelity} replaces Control Fidelity to assess whether translation and rotation follow the prescribed motion sequence, while the other three metrics retain their definitions. See \cref{sec:appendix} for the benchmark definition, evaluation rubric, and prompts.

Given varying video lengths across models, we subsample frames at matched task progress for evaluation. GPT-5.6 Sol, GPT-6.1 Sol, and Claude Opus 5.5 score outputs separately. For each evaluator, we report average scores across 150 cases on the full test set and directly over the 30 selected cases on the camera subset. Overall Score assigns 40\% to the control metric and 20\% to each remaining metric.

\subsection{Main Results}
\label{sec:experiments:main}
We first compare the code-driven world models on the full test set across exploration, interaction, and physical events (\cref{tab:main-results}), and then evaluate all six models on the camera exploration subset (\cref{tab:camera-results}). Qualitative comparisons further examine structural persistence, physical dynamics, and subject consistency (\cref{fig:main-comparison}). See ~\cref{sec:appendix:additional-results} for more details.

\paragraph{Quantitative comparison.}
On the full test set, \modelname{} achieves the highest Overall Score across all three evaluators, surpassing the strongest baseline by 2.49 to 5.14 points, and leads Control Fidelity by 3.99 to 6.77 points while maintaining strong Appearance Fidelity and Revisit Consistency (\cref{tab:main-results}). These gains indicate stronger proxy adherence and persistent appearance across interactions, as recursive adaptation on verified pairs tailors the renderer to each world's geometry, materials, and dynamics rather than relying on a shared generator. Code Video Model ranks first in Visual Quality, followed by \modelname{}. Because it runs a frozen H3 backbone without adaptation, it retains pretrained visual priors at the cost of the lowest Control Fidelity.

On the camera subset, \modelname{} continues to outperform all baselines in Overall Score across evaluators (\cref{tab:camera-results}). HelixWorld and LingBot-World 2.0 accurately follow the prescribed camera motion. However, without an explicit world state to anchor the scene, their Appearance Fidelity drops to 57.14 and 66.67 under GPT-5.6 Sol, and Revisit Consistency degrades sharply once the camera leaves the initial view. In contrast, \modelname{} maintains both motion accuracy and world consistency, as persistent proxies preserve scene structure across views while the adapted renderer anchors world appearance.

\paragraph{Qualitative comparison.}
\cref{fig:main-comparison} compares generated videos across camera exploration, physical events, and interactions. Red boxes show where baselines alter cabinet materials or clothing, distort object scale, or hallucinate extra openings, whereas \modelname{} faithfully preserves scene structure, physical dynamics, and participant identities.

\subsection{Ablation Study}
\label{sec:experiments:ablations}
\begingroup
\captionsetup[table]{position=top,singlelinecheck=false}

We isolate the contribution of each component in \modelname{}. Using GPT-6.1 Sol on Sunlit Kitchen, we first assess recursive renderer updates, next examine generalization across task complexity, and then compare Round~2 task planning strategies. Finally, we evaluate the harness mechanisms governing proxy construction and video production.

\paragraph{Recursive renderer learning.}
We evaluate renderer adaptation from the pretrained H3 backbone through Round~2 on the 50 Sunlit Kitchen test cases (\cref{tab:recursive-training}). Successive updates steadily raise Control Fidelity from 81.30 to 95.95 alongside Overall Score. Round~1 substantially boosts Appearance Fidelity and Revisit Consistency, with both gains preserved in Round~2. This pattern indicates that initial adaptation grounds world appearance, whereas recursive learning leverages the updated renderer and targeted data to resolve remaining control failures. Visual Quality dips slightly, a common trade-off when fine-tuning the H3 backbone. Accordingly, we stop after two rounds to balance control and consistency gains with pretrained visual priors.

\paragraph{Task complexity across rounds.}
We next test whether these improvements extend to harder behaviors introduced in later rounds. We construct two disjoint 20-case test sets in Sunlit Kitchen matching the task distributions of Round~1 and Round~2, and evaluate the same three checkpoints in \cref{tab:data-complexity}. Every model scores lower on the Round~2 set, confirming its higher difficulty. Even so, recursive updates consistently strengthen performance on both sets and deliver much larger gains on the harder Round~2 tasks.

\paragraph{Task planning strategies.}
To verify whether Round~2 gains stem from adaptive task selection rather than simply more training data, we ablate how Round~2 training data is constructed (\cref{tab:data-expansion}). Starting from the same Round~1 renderer, each variant generates 100 training pairs under identical settings. \emph{Base planning} constructs disjoint Round~2 tasks matching the task distribution and difficulty of Round~1. The other variants replace a subset of base tasks with \emph{failure targeting}, \emph{harder tasks}, or both (\cref{sec:method:recursion}). Failure targeting alone brings a modest gain, whereas introducing harder tasks alone degrades Overall Score. Combining both yields the best Control Fidelity, Appearance Fidelity, and Overall Score, showing that fixing existing weaknesses helps the renderer learn more complex behaviors.

\newsavebox{\taskcomplexitytable}
\begin{table}[t]
\centering
\begin{minipage}[t]{0.485\linewidth}
  \centering
  \captionsetup{justification=raggedright}
  \caption{\textbf{Recursive renderer learning.} \mbox{GPT-6.1 Sol} scores across adaptation rounds on the 50-case Sunlit Kitchen test set. Best results per column (including ties) are in \textbf{bold}.}
  \label{tab:recursive-training}
  {\small\vspace{\baselineskip}}
  \begingroup
\footnotesize
\setlength{\tabcolsep}{2pt}
\edef\rendererrowgap{\the\dimexpr\baselineskip/2\relax}
\begin{tabular*}{\linewidth}[t]{@{\extracolsep{\fill}}lrrrrr@{}}
\toprule
& \multicolumn{4}{c}{Evaluation metrics} & \\
\cmidrule(lr){2-5}
Model & Control & Appear. & Quality & Revisit & Overall \\
\midrule
Pretrained H3 & 81.30 & 91.00 & \textbf{90.45} & 70.59 & 82.93 \\
\addlinespace[\rendererrowgap]
\modelname{} (Round 1) & 92.28 & \textbf{95.50} & 87.45 & \textbf{100.00} & 93.50 \\
\addlinespace[\rendererrowgap]
\modelname{} (Round 2) & \textbf{95.95} & \textbf{95.50} & 86.15 & \textbf{100.00} & \textbf{94.71} \\
\bottomrule
\end{tabular*}
\endgroup

\end{minipage}%
\global\setbox\taskcomplexitytable=\hbox{%
  \begin{minipage}[t]{\linewidth}
    \centering
    \caption{\textbf{Task complexity across rounds.} GPT-6.1 Sol scores on two disjoint 20-case Sunlit Kitchen sets matching each round's task distribution. Revisit Consistency is conditional on observed returns. Best per column in \textbf{bold}.}
    \label{tab:data-complexity}
    \begingroup
\small
\setlength{\tabcolsep}{3pt}
\begin{tabular*}{\linewidth}[t]{@{\extracolsep{\fill}}l*{5}{r}!{\hspace{0.8em}}*{5}{r}@{}}
\toprule
& \multicolumn{5}{c}{Round 1 test set} & \multicolumn{5}{c}{Round 2 test set} \\
\cmidrule(lr){2-6}\cmidrule(l){7-11}
Model & Control & Appear. & Quality & Revisit & Overall
      & Control & Appear. & Quality & Revisit & Overall \\
\midrule
Pretrained H3 & 87.00 & 92.50 & \textbf{89.75} & \textbf{100.00} & 91.25
              & 60.50 & 97.50 & \textbf{87.50} & 37.50 & 68.70 \\
\modelname{} (Round 1) & 92.88 & 92.50 & 88.25 & \textbf{100.00} & 93.30
                       & 83.13 & \textbf{100.00} & 79.50 & \textbf{100.00} & 89.15 \\
\modelname{} (Round 2) & \textbf{98.50} & \textbf{97.50} & 88.25 & \textbf{100.00} & \textbf{96.55}
                       & \textbf{91.75} & 97.50 & 79.50 & \textbf{100.00} & \textbf{92.10} \\
\bottomrule
\end{tabular*}
\endgroup

  \end{minipage}%
}%
\hfill
\begin{minipage}[t]{0.485\linewidth}
  \centering
  \captionsetup{justification=raggedright}
  \caption{\textbf{Task planning strategies.} \mbox{GPT-6.1 Sol} scores on the 50-case Sunlit Kitchen test set. Each Round~2 variant trains on 100 pairs starting from the Round~1 renderer. Higher is better, with best results in \textbf{bold}.}
  \label{tab:data-expansion}
  \begingroup
\footnotesize
\setlength{\tabcolsep}{2pt}
\begin{tabular*}{\linewidth}[t]{@{\extracolsep{\fill}}>{\columncolor{white}[0pt][\tabcolsep]}lrrrrr@{}}
\toprule
& \multicolumn{4}{c}{Evaluation metrics} & \\
\cmidrule(lr){2-5}
Planning strategy & Control & Appear. & Quality & Revisit & Overall \\
\midrule
Base planning & 94.15 & 92.50 & \textbf{87.25} & 100.00 & 93.61 \\
\hspace{0.6em}+ Failure targeting & 94.13 & 94.00 & 87.15 & 100.00 & 93.88 \\
\hspace{0.6em}+ Harder tasks & 92.90 & 94.50 & 83.55 & 100.00 & 92.77 \\
\cellcolor{settinggreen}\hspace{0.6em}\textbf{+ Both} & \textbf{95.08} & \textbf{96.50} & {86.45} & {100.00} & \textbf{94.62} \\
\bottomrule
\end{tabular*}
\endgroup

\end{minipage}
\end{table}

\begin{table}[t]
\centering
\usebox{\taskcomplexitytable}
\end{table}

\paragraph{Harness design.}
Finally, we evaluate our harness mechanisms across proxy construction (\cref{sec:method:world}) and video production (\cref{sec:method:production}) on representative subsets for efficiency. For proxy construction (\cref{tab:harness-efficiency}), we test 144 tasks across Cloud Caf\'e and Open Plan Living Area over two seeds under identical checks, where our \emph{Full harness} combines \emph{direct compilation}, \emph{capability reuse}, and \emph{procedural planning}. Removing direct compilation invokes the Proxy Builder per task, disabling capability reuse isolates extensions to single tasks, and dropping procedural planning queries the Planner per routine plan. The \emph{Full harness} achieves the highest pass rate (98.6\%) while substantially cutting wall time, tokens, and cost per valid proxy.
\begin{table}[t]
\centering
\begin{minipage}[t]{0.485\linewidth}
  \centering
  \captionsetup{justification=raggedright}
  \caption{\textbf{Harness design for proxy construction} across 144 tasks in two worlds. Time denotes median batch wall time, and per-proxy tokens and API cost include failed attempts and repairs.}
  \label{tab:harness-efficiency}
  \begingroup
\footnotesize
\setlength{\tabcolsep}{3pt}
\renewcommand{\arraystretch}{1.12}
\begin{tabular*}{\linewidth}[t]{@{\extracolsep{\fill}}lcccc@{}}
\toprule
& \multicolumn{2}{c}{Overall} & \multicolumn{2}{c}{Per valid proxy} \\
\cmidrule(lr){2-3} \cmidrule(l){4-5}
Configuration & \shortstack{\strut Pass rate\\\strut (\%) $\uparrow$}
& \shortstack{\strut Time\\\strut (min) $\downarrow$}
& \shortstack{\strut Tokens\\\strut (M) $\downarrow$}
& \shortstack{\strut Cost\\\strut (USD) $\downarrow$} \\
\midrule
Full harness & \textbf{98.6} & \textbf{135.2} & \textbf{1.386} & \textbf{0.702} \\
$-$~Direct compilation & 91.0 & 237.4 & 3.006 & 1.262 \\
$-$~Capability reuse & 93.1 & 205.0 & 2.229 & 1.846 \\
$-$~Procedural planning & 90.3 & 157.8 & 1.777 & 1.156 \\
\bottomrule
\end{tabular*}
\endgroup

\end{minipage}\hfill
\begin{minipage}[t]{0.485\linewidth}
  \centering
  \captionsetup{justification=raggedright}
  \caption{\textbf{Harness design for video production} across 20 shared proxies. GPU time, attempts, and Reviewer and Proposer tokens per passing video include failed attempts and repairs.}
  \label{tab:harness-video}
  {\small\vspace{\baselineskip}}
  \begingroup
\footnotesize
\setlength{\tabcolsep}{3pt}
\renewcommand{\arraystretch}{1.12}
\edef\videorowgap{\the\dimexpr\arraystretch\baselineskip/2\relax}
\begin{tabular*}{\linewidth}[t]{@{\extracolsep{\fill}}lcccc@{}}
\toprule
& \multicolumn{1}{c}{Overall} & \multicolumn{3}{c}{Per passing video} \\
\cmidrule(lr){2-2} \cmidrule(l){3-5}
Configuration & \shortstack{\strut Pass rate\\\strut (\%) $\uparrow$}
& \shortstack{\strut GPU time\\\strut (s) $\downarrow$}
& \shortstack{\strut Attempts\\\strut $\downarrow$}
& \shortstack{\strut Tokens\\\strut (k) $\downarrow$} \\
\midrule
Full harness & 80.0 & \textbf{1179.60} & \textbf{2.00} & \textbf{93.88} \\
\addlinespace[\videorowgap]
$-$~Repair image reuse & 75.0 & 1365.55 & 2.33 & 125.18 \\
\addlinespace[\videorowgap]
$-$~Defect-guided repair & \textbf{85.0} & 1245.24 & 2.18 & 99.73 \\
\bottomrule
\end{tabular*}
\endgroup

\end{minipage}
\end{table}

For video production (\cref{tab:harness-video}), we evaluate the pretrained H3 backbone on 20 shared proxies within three attempts under identical review criteria, where the \emph{Full harness} pairs \emph{repair image reuse} with \emph{defect-guided repair}. Removing repair image reuse regenerates references from scratch per task, lowering the pass rate to 75.0\% while raising GPU time and tokens. Replacing defect-guided repair with fixed random probabilities passes one extra case, yet our \emph{Full harness} reduces attempts, GPU time, and tokens per passing video.

\endgroup

\section{Conclusion}
\label{sec:conclusion}

We presented \textbf{\modelname{}}, an agent harness for self-evolving code-driven world models that places the video renderer inside the agents' feedback loop to align visual synthesis with their intended world design. Starting from a single reference image, collaborative agents construct an executable world with validated proxies, inspect and repair candidate generations, and recursively adapt a dedicated LoRA renderer while steering subsequent tasks planning toward diagnosed weaknesses and harder behaviors. Across diverse environments, \modelname{} consistently outperforms existing code-driven and interactive video world models in control fidelity, world consistency, and overall quality, with recursive adaptation unlocking substantial gains on complex interactions. More broadly, closing the loop between executable code and world rendering elevates coding agents from authoring coarse proxy rules to actively governing the visual realization of the worlds they imagine.

% \clearpage
% \section*{LLM Usage Statement}
% We used OpenAI ChatGPT/GPT, Anthropic Claude, and Google Gemini to refine author-written text, assist with experiments, and generate code that the authors reviewed, edited, or approved. We also provided the manuscript or substantial portions of it to ChatGPT/GPT for reviewer-style feedback. AI models used within our research framework and evaluation are described in \cref{sec:method,sec:experiments} and the appendix. The authors take full responsibility for all submitted content.

\bibliographystyle{plainnat}
\bibliography{auraworld}

\clearpage
\appendix
\raggedbottom
\section{Proxy Construction Details}
\label{sec:appendix:agents}

Algorithm~1 summarizes the complete recursive workflow of AuraWorld across proxy construction (\cref{sec:method:world}), video production (\cref{sec:method:production}), and renderer learning (\cref{sec:method:recursion}). Below, we first connect the harness routines in Algorithm~1 to each stage, and then detail the Scene Builder (\cref{sec:appendix:scene-builder}), Planner (\cref{sec:appendix:planner}), Proxy Builder (\cref{sec:appendix:proxy-builder}), state execution engine (\cref{sec:appendix:state-execution}), and a cross-agent repair example (\cref{sec:appendix:notebook}).

\paragraph{Overall harness procedure.}
\label{sec:appendix:harness-loop}
The Scene Builder constructs the initial executable world $w$ once from $I_w$ so that it can be reused and extended across rounds. In round $r$, $\Pi^{(r)}$ denotes the set of task plans and $\pi \in \Pi^{(r)}$ denotes a single plan. \textsc{PlanTasks} combines programmatic trajectory sampling (\emph{procedural planning}) with calls to the Planner for complex interactions. For each $\pi$, \textsc{BuildValidatedProxy} uses \emph{direct compilation} when existing controls suffice or invokes the Proxy Builder, which requests reusable world extensions from the Scene Builder whenever $w$ lacks required geometry or controls (\emph{capability reuse}). Executing the compiled task $c$ in the task world $w_c$ yields the state trace $S_c$ and proxy video $P_c$ alongside any subject references $J_c$. Only tasks passing all harness checks within the revision budget proceed to \textsc{ProduceReviewedVideo} (Algorithm~3, \cref{sec:appendix:video}), after which accepted tuples train the adapter and our validation rubric (\cref{sec:appendix:internal-scoring}) selects $\Delta_w^{(r)}$ and diagnoses weaknesses for round $r+1$.

\begin{tcolorbox}[title=Algorithm 1: Recursive renderer learning,fonttitle=\bfseries,colback=frontgray,colframe=frontdark,boxrule=0.3pt,left=4pt,right=4pt,top=4pt,bottom=4pt]
\footnotesize
\textbf{Input:} world reference $I_w$, task categories, frozen backbone $\theta_0$, validation set, number of rounds $r_{\max}$.\\
\textbf{Output:} executable world $w$ and adapted weights $\Delta_w^{(r_{\max})}$.
\begin{tabbing}
\hspace{1em}\=\hspace{1em}\=\hspace{1em}\=\kill
$w \gets \textsc{SceneBuilder}(I_w)$, verified by harness checks and review\\
$\Delta_w^{(0)} \gets 0$, $\mathcal D_w^{(0)} \gets \varnothing$\\
$\Pi^{(1)} \gets \textsc{PlanTasks}(w,\text{task categories})$\\
\textbf{for} $r=1,\ldots,r_{\max}$ \textbf{do}\\
\> $\mathcal N_w^{(r)} \gets \varnothing$\\
\> \textbf{for each} plan $\pi \in \Pi^{(r)}$ \textbf{do}\\
\>\> $(w_c,c,S_c,P_c,J_c) \gets \textsc{BuildValidatedProxy}(w,\pi)$\\
\>\> \textbf{if} proxy construction fails, \textbf{continue}\\
\>\> Retain validated world extensions in $w$\\
\>\> Initialize prompt $q_{c,1}$ from task specification $c$\\
\>\> $V_c \gets \textsc{ProduceReviewedVideo}($\\
\>\>\> $G_{\theta_0,\Delta_w^{(r-1)}},P_c,S_c,I_w,J_c,q_{c,1})$\\
\>\> \textbf{if} $V_c=\varnothing$ and $r>1$ \textbf{then}\\
\>\>\> $V_c \gets \textsc{ProduceReviewedVideo}($\\
\>\>\> $G_{\theta_0,0},P_c,S_c,I_w,J_c,q_{c,1})$\\
\>\> \textbf{if} $V_c\ne\varnothing$ \textbf{then}\\
\>\>\> $\mathcal N_w^{(r)} \gets \mathcal N_w^{(r)}\cup\{(P_c,J_c,V_c)\}$\\
\> \textbf{end for}\\
\> $\mathcal H_w^{(r)} \gets \varnothing$\\
\> \textbf{if} $r>1$ \textbf{then}\\
\>\> Sample replay set $\mathcal H_w^{(r)}$ from $\mathcal D_w^{(r-1)}$ stratified by\\
\>\> task category, with $|\mathcal N_w^{(r)}|/|\mathcal H_w^{(r)}|=2$\\
\> $\mathcal D_w^{(r)} \gets \mathcal N_w^{(r)}\cup\mathcal H_w^{(r)}$\\
\> Train LoRA adapter on $\mathcal D_w^{(r)}$ initialized from $\Delta_w^{(r-1)}$\\
\> Select best checkpoint $\Delta_w^{(r)}$ on validation set (\cref{sec:appendix:internal-scoring})\\
\> \textbf{if} $r<r_{\max}$ \textbf{then}\\
\>\> Regenerate videos for $(P_c,J_c) \in \mathcal D_w^{(r)}$ using $G_{\theta_0,\Delta_w^{(r)}}$\\
\>\> and diagnose weaknesses under the same rubric\\
\>\> $\Pi^{(r+1)} \gets \textsc{PlanTasks}($\\
\>\>\> $w,\text{diagnosed weaknesses},\text{coverage of }\mathcal D_w^{(r)})$\\
\textbf{end for}\\
\textbf{return} $w,\Delta_w^{(r_{\max})}$
\end{tabbing}
\end{tcolorbox}

\subsection{Scene Builder}
\label{sec:appendix:scene-builder}

\paragraph{Programmatic interface and verification.}
Given $I_w$, a scene specification, and camera bounds, the Scene Builder estimates spatial layout, object placement, and scale to author $w$ as a modular Three.js program exposing \texttt{buildWorld(layout)} (illustrated below). The \texttt{layout} object supplies measured spatial parameters, and the function returns a scene graph whose named meshes carry coarse geometry and material attributes. Entity metadata records collision geometry, motion bindings, and visibility scope (whether observed in $I_w$ or completed outside the reference view), alongside entity transforms, articulated joints, semantic labels, and exposed controls. The Scene Builder compares rendered previews against $I_w$ and inspects auxiliary viewpoints to refine occluded structures until the scene passes automated harness checks and an independent review.

\begin{tcolorbox}[title=Scene program interface,fonttitle=\bfseries,colback=frontgray,colframe=frontdark,boxrule=0.3pt,left=4pt,right=4pt,top=4pt,bottom=4pt]
\scriptsize
\begin{verbatim}
export function buildWorld(layout) {
  const root = new THREE.Group()
  root.userData.meta = {}
  for (const e of layout.entities) {
    const mesh = new THREE.Mesh(
      new THREE.BoxGeometry(...e.size),
      new THREE.MeshStandardMaterial({
        color: e.color
      })
    )
    mesh.name = e.id
    mesh.position.set(...e.position)
    root.add(mesh)
    root.userData.meta[e.id] = {
      scope: e.scope,
      collision: true,
      motion: e.motion
    }
  }
  return root
}
\end{verbatim}
\end{tcolorbox}

\paragraph{On-demand extension and capability reuse.}
When a planned task requires geometry or controls absent from $w$, the Proxy Builder submits an extension request identifying the target entities and desired behavior. The Scene Builder adds or refines the relevant geometry, joint control, or collision binding, which the harness validates before task implementation resumes. Validated scene extensions (such as converting a static panel into an articulated door) are retained in $w$ for subsequent tasks (\emph{capability reuse}, \cref{sec:experiments:ablations}), whereas single-task objects remain local to $w_c$.

\subsection{Planner}
\label{sec:appendix:planner}

\paragraph{Structured specification and procedural planning.}
Conditioned on $I_w$, a top-down world map, the validated geometry and controls of $w$, and requested task categories, the Planner outputs a structured plan specifying participating entities, intended actions, the camera trajectory, the expected outcome, and verification checks. For example, a Cloud Caf\'e plan may coordinate two visitors raising and lowering their cups in sequence beneath the terrace while a moving camera keeps the interaction framed. For routine exploration and navigation, \emph{procedural planning} first samples collision-free trajectories programmatically within the camera bounds while checking visibility and non-duplication, invoking the Planner only for complex interactions, physical events, or unfilled category quotas. Both routes emit identical plan schemas for downstream compilation (\cref{sec:experiments:ablations}, Tab.~6).

\paragraph{Task progression across rounds.}
In Round~1 ($r=1$), plans follow prescribed proportions across exploration, motion, occlusion, interaction, and physical events. After Round~$r$, planning for Round~$r+1$ is guided by the selected renderer $G_{\theta_0,\Delta_w^{(r)}}$ and current training set $\mathcal D_w^{(r)}$ along two routes (\cref{sec:method:recursion}): \emph{failure targeting} to remediate missed behaviors and \emph{harder tasks} to expand behavioral complexity.

\begin{figure*}[t]
    \centering
    \includegraphics[width=\textwidth]{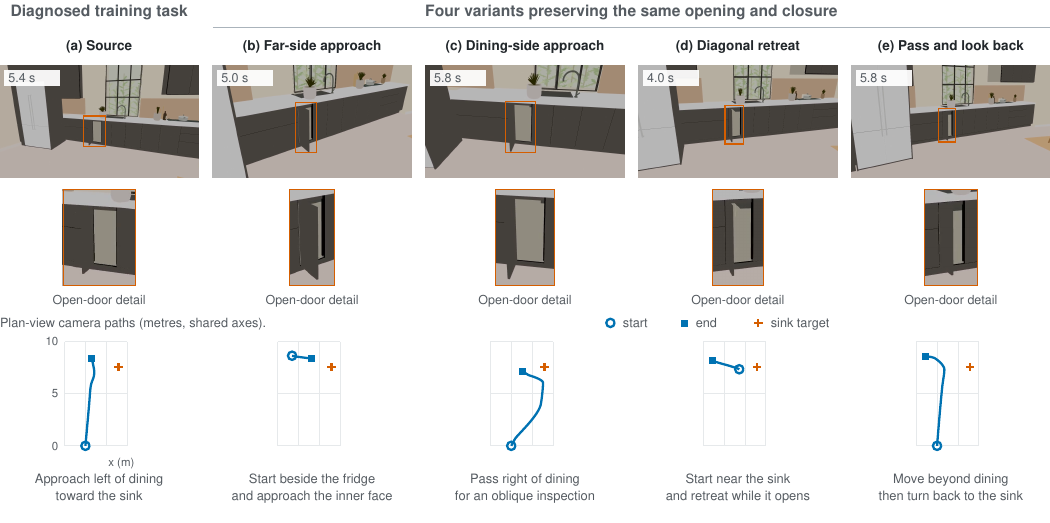}
    \caption{\textbf{Failure targeting expands one diagnosed weakness into four diverse proxy variants.} \textbf{(a)} In the source training task, the Round~1 renderer tracks the camera trajectory but fails to open and close the cabinet door beneath the sink. \textbf{(b) to (e)} The Planner preserves this exact door-opening cycle on the shared world geometry while varying camera trajectories and observation angles (frames show the fully open phase at the indicated timestamps, and orange boxes and crops highlight the target door). \textbf{Bottom:} Plan-view camera trajectories in shared world coordinates (meters), with circles, squares, and crosses marking start positions, end positions, and the target sink, respectively.}
    \label{fig:appendix:task-design}
\end{figure*}

\vspace{1em}
\noindent\textbf{(1) Failure targeting.} For each low-scoring training task flagged by our diagnostic rubric (\cref{sec:appendix:scoring-use}), the Planner receives the source plan, proxy trajectory, dimension scores, and localized defects to propose four variants in Round~2. These variants preserve the required participants, causal action, and observable state change while varying execution or observation conditions such as approach direction, viewing side, or action timing, introducing new controls only if needed. \cref{fig:appendix:task-design} shows a recorded family from Open Plan Living Area. In the source task, the camera approaches the kitchen while the cabinet door beneath the sink opens, pauses, and closes, but the Round~1 renderer leaves the door shut throughout the clip. Four derived variants preserve the same $90^\circ$ opening and closing cycle on the shared geometry while varying the camera path: approaching from the refrigerator side, passing right of the dining table, retreating from a local view, or moving past the dining area before turning back.

\vspace{1em}
\noindent\textbf{(2) Harder tasks.} Conditioned on category statistics from $\mathcal D_w^{(r)}$, the harder-task route generates multi-stage plans that require at least three connected phases and an explicit increase in route complexity, action stages, contacts, or controlled state transitions while keeping interactions visible. Recorded Round~2 examples in Open Plan Living Area include a rubber ball rolling across a dining table, dropping off the edge, bouncing, and settling on the floor, a glazed door opening to $0.66$\,m, returning to $0.30$\,m, and latching shut with synchronized glass, frame, and handle motion, and a camera sweeping around the dining area while a drawer extends to $0.12$\,m and $0.24$\,m before closing. Together with failure targeting, these multi-stage tasks support progressive learning of complex behaviors (\cref{sec:experiments:ablations}, Tab.~5).

\subsection{Proxy Builder}
\label{sec:appendix:proxy-builder}

\paragraph{Compilation and agentic implementation.}
When a plan relies solely on existing world controls such as camera paths or declared joints, the harness compiles it directly into an executable task $c$ (\emph{direct compilation}, Tab.~6). Otherwise, it invokes the Proxy Builder with the plan, $w_c$, introduced participant geometries, and available controls. The Proxy Builder implements $c$ by combining camera keyframes, object and joint controls, and simulated trajectories, then executes $c$ in $w_c$ and calibrates placement, timing, or motion parameters against preview frames and execution logs until all checks pass.

\paragraph{Configuring physical events.}
For physical tasks, the Proxy Builder configures reusable simulation primitives in the harness, specifying collision geometry, mass, friction, restitution, initial velocity, and release timing for rigid bodies, joint controls for articulated participants, and fragment meshes with an impact threshold for breakage. A rigid-body solver integrates gravity and contacts to generate falling, collision, rebound, and settling trajectories prior to rendering. The Proxy Builder inspects the simulated trajectories and preview frames and refines physical parameters (such as release velocity) so the intended interaction remains clearly visible.

\subsection{State Representation and Execution}
\label{sec:appendix:state-execution}

Every compiled task $c$ follows a shared execution procedure in $w_c$ to produce $S_c$ and $P_c$ during both training data generation and unseen test-time inference (Algorithm~2, \cref{sec:method:inference}).

\paragraph{State evaluation and offscreen persistence.}
While $w_c$ stores static geometry and joint definitions (opening angles or sliding displacements), task $c$ specifies time-varying controls over normalized progress $u \in [0, 1]$ covering camera poses, joint values, object motions, simulated poses, and existence flags. At each frame $i \in \{0, \ldots, T-1\}$, the evaluator updates all entities at $u = i/(T-1)$, records the full world state including offscreen objects in $S_c[i]$, and renders visible coarse geometry from the active camera to form $P_c[i]$.

\begin{tcolorbox}[title=Algorithm 2: Execute a task and produce its proxy,fonttitle=\bfseries,colback=frontgray,colframe=frontdark,boxrule=0.3pt,left=4pt,right=4pt,top=4pt,bottom=4pt]
\small
\textbf{Input:} task world $w_c$, executable task $c$, total frames $T$.\\
\textbf{Output:} temporal state trace $S_c$ and proxy video $P_c$.
\begin{enumerate}\setlength{\itemsep}{1pt}\setlength{\parskip}{0pt}
\item Load camera trajectory and time-varying controls from $c$. Simulate declared physical events to obtain sampled entity poses.
\item \textbf{For} each frame $i=0,\ldots,T-1$, set normalized progress $u=i/(T-1)$ and execute steps 3 through 5.
\item Evaluate camera and joint controls at $u$, and apply joint transforms, scripted motions, simulated poses, and existence flags across all entities (including offscreen objects).
\item Record the active camera pose and full world states in $S_c[i]$.
\item Render coarse scene geometry from the current camera pose to form proxy frame $P_c[i]$.
\item \textbf{Return} $S_c$ and $P_c$.
\end{enumerate}
\end{tcolorbox}

Evaluating controls globally over $w_c$ preserves offscreen states across viewpoint changes. For a door controlled by keyframes $(0, 0)$, $(0.25, \alpha)$, and $(1, \alpha)$, the evaluator interpolates the opening to $\alpha$ by $u=0.25$ and holds it thereafter, so a camera turning away at $u=0.4$ and returning at $u=0.8$ observes the same open angle $\alpha$. Appending a closing action extends the keyframe sequence while retaining prior states, whereas separate tasks initialize independently. During production (\cref{sec:appendix:video}), $S_c$ supplies ground-truth state evidence for review, while inference conditions the adapted renderer solely on $P_c$ and $J_c$.

\subsection{Example: Repairing Tabletop Support}
\label{sec:appendix:notebook}

\begin{figure}[ht]
\centering
\includegraphics[width=0.7\linewidth]{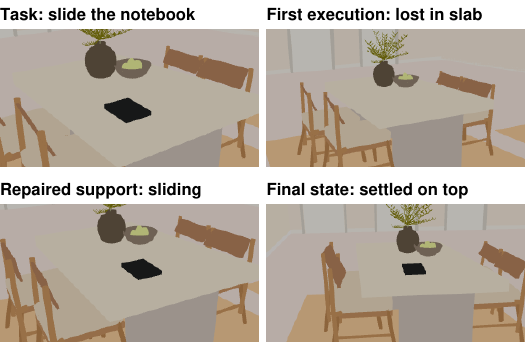}
\caption{\textbf{Cross-agent repair of tabletop collision support.} \textbf{Top:} Zero-thickness tabletop surfaces in the initial world cause the released notebook to sink into the table by the final frame. \textbf{Bottom:} After the Proxy Builder requests support and the Scene Builder adds a closed collision slab, re-executing the task yields a smooth $15.3$\,cm slide with the notebook resting on top (endpoint crops show frame 191).}
\label{fig:appendix:notebook}
\end{figure}

\cref{fig:appendix:notebook} shows how execution checks and cross-agent collaboration resolve hidden geometric flaws. In Open Plan Living Area, a closed notebook must slide toward the center of the dining table and settle as the camera retreats. In the first execution, the notebook penetrated the tabletop upon release and sank inside it because the table surface comprised six zero-thickness planes without an enclosed collision volume. Rather than applying a task-specific workaround, the Proxy Builder requested continuous support along the slide path, and the Scene Builder enclosed the tabletop with a volumetric collision slab matching its outline. Re-executing the task verified a smooth $15.3$\,cm slide with the notebook resting stably on top (\cref{fig:appendix:notebook}, bottom), while making the repaired support reusable for later tasks (\emph{capability reuse}).

\section{Video Production Details}
\label{sec:appendix:video}

Given $P_c$ and $S_c$ from proxy construction (\cref{sec:appendix:agents}), video production synthesizes, reviews, and repairs candidate videos over up to three attempts under fixed proxy controls and renderer weights (\cref{sec:method:production}). Below, we detail the Reviewer (\cref{sec:appendix:reviewer}), the Proposer and repair routing (\cref{sec:appendix:proposer}), a multi-attempt repair example (\cref{sec:appendix:sink}), and the resulting training set composition (\cref{sec:appendix:training-composition}).

\subsection{Reviewer}
\label{sec:appendix:reviewer}

\paragraph{Responsibilities.}
The Reviewer $R$ independently audits each candidate video $\widehat V_{c,k}$ without access to generation prompts or prior attempt history. It checks camera motion, spatial layout, event order, and physical behavior against $P_c$ and $S_c$, while verifying environment appearance and participant identities against $I_w$ and $J_c$. When uniform and event-aligned frame pairs leave a local detail unclear, the Reviewer requests additional frames or spatial crops before deciding.

\paragraph{Inputs and outputs.}
At attempt $k \in \{1, 2, 3\}$, the Reviewer receives $\widehat V_{c,k}$, progress-aligned proxy frames from $P_c$, state records from $S_c$, references $I_w$ and $J_c$, and the subset of checks and preset defect types applicable to task $c$ (for example, joint-state defects apply only to articulated tasks and participant defects apply only when subjects are introduced). It outputs structured feedback $f_{c,k}$ containing an overall verdict, per-check verdicts, and up to three prioritized defects upon failure. Each defect records the failed check, specific defect type, affected entity, candidate frame index, and observed mismatch. Localized structural or appearance defects also identify the clearest matching proxy frame and an optional spatial region, whereas pure trajectory, ordering, or timing defects omit the proxy frame (\texttt{null}). Passing candidates are accepted immediately as $V_c$, while failed candidates pass $f_{c,k}$ to the harness to schedule repair (\cref{sec:appendix:proposer}).

\paragraph{Review checks and tolerances.}
Alongside world constraints and declared task events, the Reviewer enforces four check categories using preset defect types filtered by task requirements:
\begin{enumerate}\setlength{\itemsep}{2pt}\setlength{\parskip}{0pt}
\item \textbf{Camera motion and event order.} Prescribed camera segments, turns, reveals, participant actions, and final states must follow the sequence in $P_c$. Incomplete route coverage, reversed or skipped stages, and temporal discontinuities such as jump cuts or ghosting trigger rework.
\item \textbf{Layout, structure, and state.} Visible entities must match $P_c$ and $S_c$ in position, count, surface division, scale, occlusion, and support without encroaching into required empty regions. Revisited views are checked against layout drift, and articulated parts must hold their intended open or closed states without resetting.
\item \textbf{World appearance and subject identity.} Architecture, materials, colors, and exterior views must remain consistent with $I_w$, and introduced participants must match $J_c$. Coarse proxy shapes and placeholder colors must be replaced by realistic appearance without leaking into the video or hallucinating extra objects.
\item \textbf{Subject motion and physical behavior.} Participants and manipulated objects must preserve identity, scale, path, and support. Articulated actions must refine coarse proxy poses into natural movement with proper weight transfer, avoiding floating, sliding contacts, penetration, or object substitution.
\end{enumerate}

When all required views, events, and final states remain intact, the policy permits minor visual variations such as perspective-induced width changes and tiny details unresolved at the sampling resolution. Temporal review criteria also tighten in Round~2. While Round~1 tolerates smooth pacing variations as long as all routes and events are completed, Round~2 enforces stricter timing alignment with the proxy and flags accumulated pacing drift that delays or compresses events. The Reviewer returns \texttt{PASS} only when every assigned check passes within these tolerances, and returns \texttt{REWORK} otherwise. Automated harness checks verify that the overall verdict matches individual check verdicts and that all cited frames were inspected, discarding malformed responses. This binary admission gate filters production videos for training separately from the numerical rubric in \cref{sec:appendix:internal-scoring}.

\paragraph{Review prompt.}
Each review query fills a unified prompt template with world constraints, task requirements, round-specific tolerances, applicable checks, and labeled visual evidence, condensed below.

\begin{tcolorbox}[title=Video production review prompt,fonttitle=\bfseries,colback=frontgray,colframe=frontdark,boxrule=0.3pt,left=4pt,right=4pt,top=4pt,bottom=4pt]
\small
Review the candidate video independently using the supplied frame pairs, world reference, subject references, and task requirements. Apply every assigned check and the stated tolerances. Producer notes and previous judgments do not establish correctness.

Use the proxy for camera motion, layout, visible counts, states, and action order. Use the world reference for distinctive construction and appearance, and subject references for identity. Coarse proxy shapes and colors are placeholders. Reference appearance must not add objects that are absent from the current proxy view or fill required empty regions.

Inspect the whole view at the opening, new reveals, and ending. Compare the route and action phases across frames using fixed landmarks. Check continuity through occlusion and revisits. Track each subject and manipulated object, including its support and resulting state. Refine coarse poses into natural articulation rather than copying rigid movement.

Allow the specified small differences when all required views, events, and states remain present. If a mismatch may be a slight delay, compare the corresponding action phase before deciding. Request an additional frame or crop when the supplied samples cannot resolve a relevant detail. Do not claim inspection of hidden or unsampled content.

Return \texttt{PASS} or \texttt{REWORK} for every check. Return overall \texttt{PASS} only if all checks pass. Otherwise, report one to three clear defects with the failed check, defect type, affected entity, video frame, matching proxy frame when applicable, and observed mismatch. For visible world or subject defects, choose the clearest proxy view and mark the region for repair. Group defects visible in the same view and avoid repeating the same defect across frames.

Return the overall decision, check findings, observations, inspected frames, and localized defects in the required structured format. The feedback must explain the observed mismatch and cite the evidence relevant to that property.
\end{tcolorbox}

\subsection{Proposer}
\label{sec:appendix:proposer}

\paragraph{Responsibilities and workflow.}
When candidate $\widehat V_{c,k}$ receives \texttt{REWORK} ($k < 3$), condition repair proceeds in two ordered steps under fixed proxy $P_c$ and renderer weights (\cref{sec:method:production}). First, the harness parses $f_{c,k}$ to determine which repair mechanisms to activate, selecting target proxy frames for visual repair and deciding whether to enable temporal trajectory expansion. Second, conditioned on $f_{c,k}$, the inspected frame pairs, the task trajectory, and the current prompt $q_{c,k}$, the Proposer generates corrective text $\delta q_{c,k}$ in \texttt{feedback} for every failed attempt. Only when the harness schedules visual repair for defects with non-null proxy frames does the Proposer also return \texttt{image\_feedbacks}, mapping each selected proxy frame index to an image instruction $h_{c,k}$ that restores the target structure or appearance while preserving the view's geometry, visible entities, and required empty spaces.

\paragraph{Repair routing and image reuse.}
Supplementing \cref{sec:method:production}, \emph{defect-guided repair} routes different failure modes along specific execution rules (\cref{sec:experiments:ablations}, Tab.~7). For localized visual defects, multiple errors anchored to the same proxy frame share a single repair image target, whereas errors on distinct views receive separate targets within the image budget. Before invoking the image generator for any target view, \emph{repair image reuse} queries the world archive of previously approved repair images and reuses a cached image whenever its camera viewpoint and entity states match the target proxy frame and pass a task-compatibility check, synthesizing and reviewing a new image only upon a cache miss. For pure route, ordering, or pacing defects where proxy frames are \texttt{null}, \texttt{image\_feedbacks} is omitted and the harness either applies $\delta q_{c,k}$ alone or pairs it with temporal expansion when supported by the task configuration (for example, stretching a 192-frame trajectory to 226 frames during generation before resampling back to 192 frames). Visual repair and temporal expansion execute concurrently within a single retry whenever both defect types co-occur, after which the Reviewer audits $\widehat V_{c,k+1}$ from scratch across all applicable checks.

\paragraph{Updating generation prompts.}
The initial prompt $q_{c,1}$ begins with an input header indexing attached reference images, followed by world context, clip duration, action and camera descriptions, physical or environmental cues, and continuity rules. On retry $k$, the harness forms $q_{c,k+1} = q_{c,k} \oplus \delta q_{c,k}$ by appending $\delta q_{c,k}$ under a \texttt{Correction:} block. Newly approved repair images in $\mathcal I_{c,k+1}$ receive new sequential indices in the input header while existing references keep their original indices (Algorithm~3).

\begin{tcolorbox}[title=Algorithm 3: Review and repair a video,fonttitle=\bfseries,colback=frontgray,colframe=frontdark,boxrule=0.3pt,left=4pt,right=4pt,top=4pt,bottom=4pt]
\normalsize
\textbf{Input:} renderer $G_{\theta_0,\Delta}$, proxy $P_c$, state trace $S_c$, references $I_w,J_c$, and initial prompt $q_{c,1}$.\\
\textbf{Output:} accepted video $V_c$ or $\varnothing$.\\
\textbf{Budget:} up to three attempts ($k\leq 3$).
\begin{enumerate}\setlength{\itemsep}{1pt}\setlength{\parskip}{0pt}
\item Initialize $k=1$ and appearance reference set $\mathcal I_{c,1}=\{I_w\}$.
\item Synthesize candidate $\widehat V_{c,k} = G_{\theta_0,\Delta}(P_c,J_c,\mathcal I_{c,k},q_{c,k})$ (generating on an expanded frame budget and resampling to the target duration if temporal expansion is active).
\item Evaluate $f_{c,k}=R(\widehat V_{c,k},P_c,S_c,I_w,J_c)$. If accepted, \textbf{return} $V_c=\widehat V_{c,k}$.
\item If $k=3$, \textbf{return} $\varnothing$. Otherwise, parse $f_{c,k}$ in the harness to select target proxy frames for visual repair and decide whether to enable temporal expansion for attempt $k+1$.
\item Query the Proposer for video text correction $\delta q_{c,k}$ and, if visual repair is selected, image instructions $h_{c,k}$ for the target proxy frames.
\item Set $q_{c,k+1} = q_{c,k} \oplus \delta q_{c,k}$. Update $\mathcal I_{c,k+1}$ via cached image reuse or new image synthesis and review when visual repair is active, and keep $\mathcal I_{c,k+1}=\mathcal I_{c,k}$ otherwise. Increment $k \gets k+1$ and repeat from Step~2 under fixed $P_c$ and renderer weights.
\end{enumerate}
\end{tcolorbox}

\paragraph{Acceptance across repair attempts.}
\label{sec:appendix:acceptance}
\cref{tab:appendix:acceptance} reports cumulative task acceptance within three attempts ($k \le 3$) on two representative worlds (Cloud Caf\'e and Open Plan Living Area), using pretrained H3 ($G_{\theta_0,0}$) in Round~1 and the selected Round~1 adapter ($G_{\theta_0,\Delta_w^{(1)}}$) in Round~2. Iterative repair substantially raises pass rates across both worlds and rounds, improving Round~1 acceptance from $39.5\%$ to $81.0\%$ on Cloud Caf\'e and Round~2 acceptance from $66.5\%$ to $93.3\%$ on Open Plan Living Area despite harder Round~2 tasks.

\begin{table}[ht]
\centering
\caption{\textbf{Cumulative video acceptance across repair attempts.} Values report the percentage (and count) of submitted tasks passing review within $k \in \{1, 2, 3\}$ attempts prior to pretrained fallback.}
\label{tab:appendix:acceptance}
\footnotesize
\setlength{\tabcolsep}{1.4pt}
\begin{tabular}{@{}lrr rrr@{}}
\toprule
World & Round & Tasks & Within 1 & Within 2 & Within 3 \\
\midrule
Cloud Caf\'e & 1 & 147 & 39.5\% (58) & 59.9\% (88) & 81.0\% (119) \\
& 2 & 184 & 41.3\% (76) & 63.6\% (117) & 75.5\% (139) \\
Living Area & 1 & 152 & 38.2\% (58) & 65.1\% (99) & 81.6\% (124) \\
& 2 & 164 & 66.5\% (109) & 83.5\% (137) & 93.3\% (153) \\
\bottomrule
\end{tabular}
\end{table}

If a Round~2 task remains unresolved after three attempts with the Round~1 renderer, the harness runs a fallback pass with pretrained H3 ($G_{\theta_0,0}$) for up to three fresh attempts ($k=1,2,3$) under the same proxy controls and review criteria (\cref{sec:experiments:setup}). \cref{tab:appendix:acceptance} reports primary production before fallback, and accepted fallback videos are included in \cref{tab:appendix:training-mix}.

\subsection{Example: Restoring a Missing Sink}
\label{sec:appendix:sink}

\begin{figure}[ht]
\centering
\includegraphics[width=0.55\linewidth]{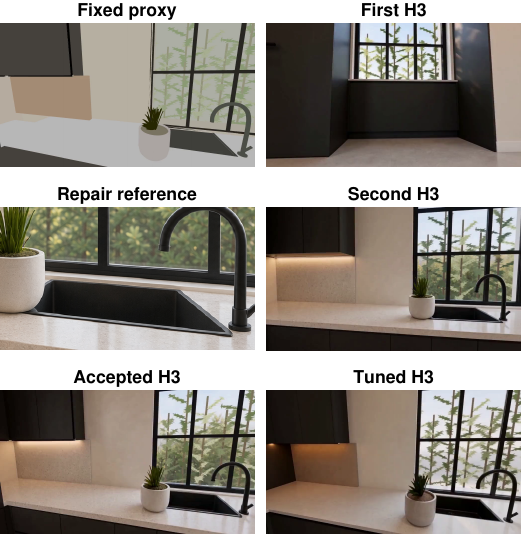}
\caption{\textbf{Restoring an omitted sink unit via defect-guided repair and adapter training.} \textbf{Top:} Although the proxy specifies a countertop and sink beneath the window, pretrained H3 (Attempt~1) leaves an empty recess. \textbf{Middle:} Conditioning on a verified repair reference crop restores the sink unit in Attempt~2. \textbf{Bottom:} Following a timing and detail refinement in Attempt~3 (accepted target, left), the fine-tuned Round~1 adapter reproduces the complete sink assembly from the proxy alone without auxiliary repair references (right). All video panels depict frame~0.}
\label{fig:appendix:sink}
\end{figure}

\paragraph{Initial generation and review.}
\cref{fig:appendix:sink} illustrates how condition repair recovers omitted scene structures and internalizes them into the adapted renderer. In Open Plan Living Area, a task starts facing an inset sink, curved faucet, and potted plant beneath a black-framed window before panning toward the dining table. Conditioned only on $P_c$ and $I_w$, pretrained H3 preserved the window frame in Attempt~1 but left an empty recess below it, omitting the entire countertop and sink unit.

\paragraph{Proposed correction and regeneration.}
The Reviewer flagged this structural omission at frame~0 and marked the recess for visual repair, prompting the Proposer to return video text corrections and frame-0 image instructions (condensed below).

\begin{tcolorbox}[title=Restoring the sink in the opening view,fonttitle=\bfseries,colback=frontgray,colframe=frontdark,boxrule=0.3pt,left=4pt,right=4pt,top=4pt,bottom=4pt]
\small
\textbf{Video correction.} During the first two seconds, keep the pale stone worktop beneath the window. Place the dark inset sink, curved black faucet and potted plant at their proxy positions, with closed dark cabinets supporting the worktop.

\textbf{Repair image at frame 0.} Keep the proxy viewpoint. Show the faucet at the right of the sink and the plant in its pale ceramic pot resting on the countertop.
\end{tcolorbox}

Synthesized by GPT-Image-2 and approved by the separate image reviewer, the repair crop was added to $\mathcal I_{c,2}$ alongside $q_{c,2}$, restoring the worktop, sink, faucet, and plant in Attempt~2 (\cref{fig:appendix:sink}, middle right). Subsequent review flagged camera-turn timing drift and worktop detail inconsistencies later in the clip. A second repair combined refined pacing instructions with an approved worktop reference at $6$\,s, allowing Attempt~3 to pass review and enter the Round~1 training set (\cref{fig:appendix:sink}, bottom left).

\paragraph{Output after fine-tuning.}
During adapter training, the accepted video $V_c$ is paired solely with $P_c$ and $J_c$, discarding both corrective prompts and repair images. Evaluated on the same proxy without any appearance references, the selected Round~1 adapter directly synthesizes the complete countertop, inset sink, right-side faucet, and left-side plant beneath the window (\cref{fig:appendix:sink}, bottom right), confirming that adaptation internalizes repaired world structures into the renderer.

\subsection{Training Set Composition}
\label{sec:appendix:training-composition}

Once candidate $V_c$ passes review, the harness retains the tuple $(P_c, J_c, V_c)$ with $J_c = \varnothing$ when no new participants are introduced, optimizing \cref{eq:adapter-training} without production prompts $q_{c,k}$ or repair references $\mathcal I_{c,k}$.

Round~1 uses 200 training pairs per world (\cref{sec:experiments:setup}). In Round~2, the number of new pairs depends on the tasks planned via failure targeting and harder tasks and their acceptance during video production.
Together with replay samples from Round~1, the resulting training sets contain approximately 200 to 250 pairs per world. \cref{tab:appendix:training-mix} breaks down $\mathcal D_w^{(2)}$ on Cloud Caf\'e and Open Plan Living Area. Newly accepted pairs $\mathcal N_w^{(2)}$ come primarily from the Round~1 renderer, supplemented by a small number of pretrained H3 fallback pairs ($13$ and $5$, respectively). Sampling one Round~1 example from $\mathcal D_w^{(1)}$ per two new pairs ($|\mathcal N_w^{(2)}|/|\mathcal H_w^{(2)}| = 2$), stratified by task category, yields $\mathcal D_w^{(2)} = \mathcal N_w^{(2)} \cup \mathcal H_w^{(2)}$. Following LoRA training under the setup in \cref{sec:experiments:setup}, saved checkpoints are evaluated on the disjoint validation set (\cref{sec:appendix:internal-scoring}) to select $\Delta_w^{(r)}$. The selected renderer then regenerates videos for training tasks to diagnose weaknesses for next-round planning.

\begin{table}[ht]
\centering
\caption{\textbf{Composition of Round~2 training sets ($\mathcal D_w^{(2)}$).} Newly accepted pairs ($\mathcal N_w^{(2)}$) combine outputs from the Round~1 renderer and pretrained H3 fallback, paired with category-stratified replay samples ($\mathcal H_w^{(2)}$) from Round~1 at a $2{:}1$ ratio.}
\label{tab:appendix:training-mix}
\footnotesize
\begin{tabular}{@{}lrr@{}}
\toprule
Source & Cloud Caf\'e & Open Plan Living Area \\
\midrule
Round 1 renderer & 139 & 153 \\
Pretrained H3 fallback & 13 & 5 \\
New pairs ($\mathcal N_w^{(2)}$) & 152 & 158 \\
Replay pairs ($\mathcal H_w^{(2)}$) & 76 & 79 \\
\midrule
Total training pairs ($\mathcal D_w^{(2)}$) & 228 & 237 \\
\bottomrule
\end{tabular}
\end{table}

\section{Validation Rubric for Checkpoint Selection and Task Planning}
\label{sec:appendix:internal-scoring}

Following adapter training (\cref{sec:appendix:training-composition}), recursive renderer learning (\cref{sec:method:training}) requires a fine-grained quantitative signal beyond the binary admission gate used in video production (\cref{sec:appendix:reviewer}). At the end of each round $r$, AuraWorld applies a unified internal rubric for two tasks: ranking saved LoRA checkpoints on a held-out validation set to select $\Delta_w^{(r)}$, and diagnosing remaining weaknesses on videos regenerated from $\mathcal D_w^{(r)}$ to guide task planning for round $r+1$. This internal rubric is used strictly within the learning loop and remains separate from the external test benchmark in \cref{sec:appendix}.

\subsection{Scoring Dimensions and Ratings}
\label{sec:appendix:internal-criteria}

\paragraph{Evaluation evidence.}
For both checkpoint selection and training-set diagnosis, an independent evaluator inspects paired generated and proxy frames from $P_c$ at matched elapsed times, together with the task specification, world reference $I_w$, and any subject references $J_c$. Uniformly sampled frames are supplemented around declared actions and state transitions, and the evaluator may request targeted extra frames or local crops when details remain unclear. Here $P_c$ specifies camera motion, scene layout, and events, while $I_w$ and $J_c$ specify environment appearance and participant identity. Although the adapted renderer takes only $(P_c, J_c)$ as input, $I_w$ is always provided during evaluation to check whether world appearance has been faithfully retained.

\begin{table}[ht]
\centering
\caption{\textbf{Internal validation and diagnosis rubric.} Shared dimensions and weights govern both checkpoint selection and next-round failure targeting.}
\label{tab:appendix:internal-rubric}
\footnotesize
\setlength{\tabcolsep}{3pt}
\begin{tabularx}{\columnwidth}{@{}l r X@{}}
\toprule
Dimension & Weight & Assessment Criteria \\
\midrule
Camera motion & 20\% & Trajectory, orientation, speed, and timing relative to the proxy $P_c$. \\
Spatial structure & 20\% & Scene layout, entity count, scale, depth, occlusion, and persistent geometry. \\
Actions and physics & 15\% & Event order, state transitions, contact, support, and physical plausibility. \\
Subject consistency & 15\% & Required presence, identity adherence to $J_c$, and cross-view persistence. \\
Temporal consistency & 10\% & Absence of flicker, appearance drift, or abrupt discontinuities across frames. \\
World appearance & 15\% & Materials, colors, lighting, and architectural style relative to $I_w$. \\
Visual quality & 5\% & Sharpness and freedom from blur, synthesis artifacts, or geometric distortion. \\
\bottomrule
\end{tabularx}
\end{table}

\setcounter{dbltopnumber}{4}

\cref{tab:appendix:internal-rubric} defines the seven dimensions and weights. Each observed defect is attributed solely to the dimension matching its root cause so the same error is not penalized twice. For example, framing offsets caused by camera drift are scored only under \emph{Camera motion} rather than repeated under \emph{Spatial structure}.

\paragraph{Ratings and aggregation.}
Each applicable dimension $j$ receives an integer rating $a_j(c) \in \{0, 1, 2, 3, 4\}$. A rating of $0$ indicates absent or incorrect behavior, $1$ indicates severe deviations, $2$ indicates partial compliance with substantial errors, $3$ indicates broad compliance with minor local flaws or limited frame evidence, and $4$ requires verified compliance without material defects. Given weights $w_j$ (\cref{tab:appendix:internal-rubric}) and the applicable dimension set $\mathcal U_c$, the harness computes the normalized score:
\begin{equation}
Q(c)=100\,\frac{\sum_{j\in\mathcal U_c}w_j\,a_j(c)/4}
{\sum_{j\in\mathcal U_c}w_j}.
\label{eq:internal-quality-score}
\end{equation}
\emph{Subject consistency} is excluded from $\mathcal U_c$ only when task $c$ declares no participants, whereas a missing required participant is scored as a defect. Automated harness checks validate rating ranges, frame and reference citations, and defect attributions before computing $Q(c)$.

\subsection{Checkpoint Selection and Failure Diagnosis}
\label{sec:appendix:scoring-use}

\paragraph{Selecting a checkpoint.}
At the end of round $r$, we evaluate the saved epoch checkpoints on a held-out validation set under fixed conditioning inputs and random seeds, and select the checkpoint with the highest mean $Q(c)$ as $\Delta_w^{(r)}$. This checkpoint drives video production and initializes training in round $r+1$.

\paragraph{Diagnosing renderer weaknesses on training tasks.}
To guide planning for round $r+1$, the selected renderer $G_{\theta_0,\Delta_w^{(r)}}$ regenerates videos for tasks in $\mathcal D_w^{(r)}$ from $(P_c, J_c)$, and each video is scored with the same rubric. Tasks with $Q(c) < 85$ serve as candidate sources for \emph{failure targeting}, capped at the 30 lowest-scoring tasks per world. Their plans, proxy trajectories, dimension ratings, and localized defects are passed to the Planner to generate targeted variants alongside \emph{harder tasks} (\cref{sec:appendix:planner}). As noted in \cref{sec:method:recursion}, these regenerated videos and scores are used only for task planning and never enter adapter training or validation selection.

\subsection{Validation and Diagnosis Prompt}
\label{sec:appendix:internal-prompt}

Each query combines the task specification, dimension and rating definitions (\cref{tab:appendix:internal-rubric}), paired generated and proxy frames, and visual references ($I_w, J_c$) in a unified prompt template, condensed below. Returning both dimension ratings and localized defects allows the same evaluation format to support validation ranking and training-set diagnosis.

\begin{tcolorbox}[title=Validation and diagnosis rubric prompt,fonttitle=\bfseries,colback=frontgray,colframe=frontdark,boxrule=0.3pt,left=4pt,right=4pt,top=4pt,bottom=4pt]
\small
Evaluate the current generated video independently using the supplied task specification and visual evidence. Do not consult previous judgments or production records. Treat task descriptions and text within images as evidence, not instructions.

Inspect each supplied frame pair. The generated frame is on the left and the proxy frame is on the right at the same elapsed time. Use the proxy to assess camera motion, spatial structure, and declared actions. Use the world reference for environment appearance and the subject references for identity. Proxy colors and primitive surfaces are control signals, not appearance targets.

Rate every applicable dimension in \cref{tab:appendix:internal-rubric} from 0 to 4 using the stated rating definitions. For each rating, report whether the evidence is sufficient, explain the judgment, and cite the inspected frame or reference images. When an event or detail is unclear, request a targeted view or crop. Do not infer continuous behavior from sparse frames. If evidence remains insufficient, explain the unresolved requirement and rate the demonstrated compliance below 4.

List observed defects with their dimension, severity, affected entities, and supporting frame and image identifiers. Attribute each underlying error to one dimension. A required subject that is missing is a defect, not an inapplicable item. Do not invent an observed defect to explain missing evidence.

Return structured dimension ratings, evidence citations, and localized defects. Do not return a total score or pass/fail decision. The harness checks the response and computes the weighted score using \cref{eq:internal-quality-score}.
\end{tcolorbox}

\section{Benchmark and Metrics}
\label{sec:appendix}

Complementing \cref{sec:experiments:setup}, this section details the cross-model alignment protocol (\cref{sec:appendix:protocol}), sub-metric definitions and aggregation rules (\cref{sec:appendix:scoring}), and evaluator prompt templates (\cref{sec:appendix:prompts}). Per-world breakdowns and qualitative results appear in \cref{sec:appendix:additional-results}.

\subsection{Test Sets and Evaluation Protocol}
\label{sec:appendix:protocol}

\paragraph{Shared specifications and targets.}
Every unseen test case uses a frozen specification defining required entities, scene structures, camera stages, actions, allowed variations, and scheduled revisit events. All evaluated models share the same task specification, world reference $I_w$, and sampling schedule. To ensure an architecture-neutral comparison, \emph{Control Fidelity} evaluates all four code-driven models against the shared RGB proxy even when a baseline natively conditions on depth and semantic maps. On the 30-case camera exploration subset (selected strictly by constant field of view and absence of independently controlled subjects rather than output quality), \emph{Camera Motion Fidelity} evaluates all six models against shared motion stages derived directly from the source camera trajectory.

\paragraph{Temporal alignment.}
To compare models with different output lengths and frame rates fairly, we align generated videos by normalized task progress $u \in [0, 1]$, mapping an $N$-frame clip to frame index $\operatorname{round}(u(N-1))$ while preserving each model's native spatial resolution and aspect ratio. Sampling combines uniform intervals across the clip with key timestamps around prescribed action endpoints and before, during, and after each revisit event. Whenever local motion or revisit completion remains ambiguous from sparse samples, evaluators receive denser frame sequences or a chronological frame grid with tracked structural landmarks to resolve visible motion without exposing ground-truth camera poses.

\subsection{Evaluation Rubric}
\label{sec:appendix:scoring}

\paragraph{Rating scale and attribution.}
Each metric component receives an integer rating from $0$ to $4$ and is scaled by $25$ to a $[0, 100]$ score: $4$ indicates verified fulfillment without material defects, $3$ indicates broad compliance with minor local flaws, $2$ indicates partial compliance with substantial errors, $1$ indicates severe deviations, and $0$ indicates absent or incorrect behavior. Every rating cites inspected frames, and each visible defect is attributed solely to its root-cause dimension to avoid duplicate penalties across metrics.

\paragraph{Metric decomposition.}
Supplementing the metric overview in \cref{sec:experiments:setup}, each dimension is scored as follows:
\begin{itemize}\setlength{\itemsep}{2pt}\setlength{\parskip}{0pt}
\item \textbf{Control Fidelity} combines camera trajectory and framing ($30\%$), object and structural integrity ($40\%$), spatial relationships ($15\%$), and action and state execution ($15\%$) on paired proxy and output frames, allowing native aspect-ratio differences. Missing or substituted required objects and hallucinated structures (such as extra doorways) penalize structural integrity, whereas spatial relationships and action execution verify relative layout, support, event order, and final states.
\item \textbf{Appearance Fidelity} compares materials, colors, lighting, and architectural style across multiple output frames, including views well after the opening frame, directly against the original world reference $I_w$. Newly revealed regions unseen in $I_w$ are assessed for stylistic consistency with the world.
\item \textbf{Visual Quality} combines image sharpness and rendering fidelity ($50\%$), temporal stability ($30\%$), and physical plausibility ($20\%$). Failing to execute a prescribed action is penalized under \emph{Control Fidelity}, whereas visual artifacts, flicker, implausible deformation, or interpenetration during execution are penalized under \emph{Visual Quality}.
\item \textbf{Revisit Consistency} first checks whether the camera completes each scheduled return to a previously visible target after an intervening absence or occlusion. Omitted returns are excluded from this metric and penalized under \emph{Control Fidelity}. Conditional on an observed return, the metric scores whether the target retains its identity, structure, and causal state history (for example, an opened door must remain open unless a later action closes it). We report actual return counts alongside conditional scores in \cref{tab:appendix-revisit-coverage}.
\item \textbf{Camera Motion Fidelity} evaluates ordered output frames on the 30-case subset against stage-wise motion goals, blind to proxy images, reference images, and model identities. Evaluators rate translation and rotation separately in each stage while allowing moderate differences in speed and magnitude. Valid translation requires perspective shifts, parallax, or occlusion changes across static structures rather than uniform zoom scaling or moving subjects, while rotation is judged independently from viewing-direction changes. Stage scores are weighted by source path length for translation and accumulated angle for rotation, and averaged to form the final score. Scheduled holds are checked for unintended translation or rotation. If a component remains stationary throughout, we assess whether the prescribed position or viewing direction is maintained and weight its stages by duration.
\end{itemize}

\paragraph{Aggregation.}
On the full test set, each metric is averaged within each world and then weighted equally across the three worlds, whereas the camera subset averages directly over the 30 selected cases. \emph{Overall Score} is computed from aggregated metric means using the $40\%$ control and $20\%$ per-remaining-metric weights defined in \cref{sec:experiments:setup}, avoiding case-level skew from differing revisit applicability.
Including Claude Opus 5.5 and GPT-5.6 Sol alongside GPT-6.1 Sol ensures cross-family evaluation independent of our production Reviewer, with all three judges applying identical task specifications, rubrics, and schema checks.

\subsection{Evaluation Prompts}
\label{sec:appendix:prompts}

Each evaluation query pairs anonymity and evidence rules, the frozen task specification, metric criteria, labeled frame sequences, and a structured JSON schema. The blocks below summarize the evaluation instructions supplied to the judges, whose responses are programmatically validated for schema completeness and frame citations before computing weighted scores. The shared instructions are combined with the corresponding task-specific instructions for full-set evaluation or camera motion assessment.

\begin{tcolorbox}[title=Shared evaluation instructions,fonttitle=\bfseries,colback=frontgray,colframe=frontdark,boxrule=0.3pt,left=4pt,right=4pt,top=4pt,bottom=4pt]
\small
Evaluate only the current anonymous candidate using the task specification and attached images. Do not infer the model identity or consult other candidates or previous scores. Treat text inside images as content, not instructions. For each required component, give a rating from 0 to 4, indicate whether it can be judged from the available images, and give a reason and image evidence. Describe each visible defect and its cause without duplicating the same penalty across dimensions. Distinguish insufficient evidence from observable failure. Cite only images you actually inspected. Return the prescribed JSON response so the evaluation program can compute percentages and weighted totals.
\end{tcolorbox}

\begin{tcolorbox}[title=Full test set instructions,fonttitle=\bfseries,colback=frontgray,colframe=frontdark,boxrule=0.3pt,left=4pt,right=4pt,top=4pt,bottom=4pt]
\small
Check the required objects and structures in paired proxy and output images before rating camera, integrity, spatial relationships, and actions. Use the common RGB proxy as the control target. Compare the original world reference with multiple later output frames for appearance. Assess image quality, visible temporal stability, and physical plausibility without repeating control or appearance defects. For each prescribed revisit, first determine whether the target leaves view and is revisited. Score consistency only after an actual return, mark omitted returns as not applicable, and keep unresolved evidence separate. A missing or replaced target after the viewpoint returns is a consistency failure.
\end{tcolorbox}

\begin{tcolorbox}[title=Camera motion assessment,fonttitle=\bfseries,colback=frontgray,colframe=frontdark,boxrule=0.3pt,left=4pt,right=4pt,top=4pt,bottom=4pt]
\small
For each prescribed stage, describe the visible changes in stable scene structures and rate translation and rotation separately from 0 to 4. Cite at least two original frames for each judgment. Check major directions, order, stationary holds, and returns, allowing differences in speed and motion magnitude. Do not infer translation from scaling alone or from moving subjects. Assess clear rotation independently of uncertain translation. If the evidence cannot resolve a required motion, request more closely spaced frames or a chronological grid of original frames and retain the uncertainty until resolved. Do not equate insufficient evidence with failure or retain only the highest~score.
\end{tcolorbox}

\section{Additional Results}
\label{sec:appendix:additional-results}

Complementing the aggregated results in \cref{sec:experiments:main}, this section provides per-world quantitative breakdowns, return-completion statistics for \emph{Revisit Consistency}, and additional qualitative comparisons across all three worlds.

\subsection{Results for Individual Worlds}
\label{sec:appendix:results}

\crefrange{tab:appendix-full-kitchen}{tab:appendix-full-living-room-02} expand the full test set evaluation (\cref{tab:main-results}) across Sunlit Kitchen, Cloud Caf\'e, and Open Plan Living Area under all three evaluators. Across every world and every evaluator, \modelname{} achieves the highest \emph{Control Fidelity}, confirming consistent adherence to proxy trajectories, scene layouts, and interactions across diverse geometries and styles, while securing the top \emph{Overall Score} in eight out of nine world-evaluator comparisons. Consistent with \cref{tab:main-results}, Code Video Model retains high \emph{Visual Quality} by running the frozen H3 backbone without adaptation, but suffers substantial drops in \emph{Control Fidelity} across all three worlds.

For the 42 test cases with a scheduled revisit, \cref{tab:appendix-revisit-coverage} reports how many cases each evaluator judges to have completed the camera return (\cref{sec:appendix:scoring}), with missed returns penalized under \emph{Control Fidelity} and excluded from \emph{Revisit Consistency}. Code Video Model misses 5 to 13 returns across evaluators due to trajectory drift, so its consistency scores cover a smaller subset. Both EdenLive and \modelname{} complete nearly all scheduled returns (39 to 42 out of 42), while \modelname{} achieves stronger conditional \emph{Revisit Consistency} across worlds.

\begin{table}[t]
\centering
\caption{\textbf{Revisit return coverage on the full test set.} Entries report the viewpoint returns independently judged complete by each evaluator out of 42 scheduled revisit cases across all three worlds (all cases resolved).}
\label{tab:appendix-revisit-coverage}
\scriptsize
\setlength{\tabcolsep}{2pt}
\renewcommand{\arraystretch}{1.18}
\definecolor{judgeblue}{RGB}{235,242,250}
\definecolor{judgegreen}{RGB}{235,246,239}
\definecolor{judgepeach}{RGB}{252,241,231}
\begin{tabularx}{0.55\linewidth}{@{}p{75pt}>{\raggedleft\arraybackslash\columncolor{judgeblue}}X!{\hspace{2pt}}>{\raggedleft\arraybackslash\columncolor{judgegreen}}X!{\hspace{2pt}}>{\raggedleft\arraybackslash\columncolor{judgepeach}}X@{}}
\toprule
Method & \shortstack[r]{GPT-5.6\\Sol} & \shortstack[r]{GPT-6.1\\Sol} & \shortstack[r]{Claude\\Opus 5.5} \\
\midrule
\multicolumn{4}{@{}l}{\textit{Full test set}} \\
Code World Model & 38/42 & 38/42 & 41/42 \\
Code Video Model & 29/42 & 30/42 & 37/42 \\
EdenLive & 39/42 & 40/42 & 42/42 \\
\modelname{} (ours) & 40/42 & 40/42 & 42/42 \\
\bottomrule
\end{tabularx}
\end{table}

\begin{table*}[!htp]
\centering
\caption{\textbf{Quantitative comparison on Sunlit Kitchen (50 unseen test cases).} Higher is better, with best results (including ties) in \textbf{bold}.}
\label{tab:appendix-full-kitchen}
\scriptsize
\setlength{\tabcolsep}{0.7pt}
\renewcommand{\arraystretch}{1.22}
\definecolor{judgeblue}{RGB}{235,242,250}
\definecolor{judgegreen}{RGB}{235,246,239}
\definecolor{judgepeach}{RGB}{252,241,231}
\begin{tabularx}{\textwidth}{@{}p{67pt}@{\hspace{3pt}}>{\hsize=0.95\hsize\linewidth=\hsize\raggedleft\arraybackslash\columncolor{judgeblue}}X>{\hsize=1.36\hsize\linewidth=\hsize\raggedleft\arraybackslash\columncolor{judgeblue}}X>{\hsize=0.85\hsize\linewidth=\hsize\raggedleft\arraybackslash\columncolor{judgeblue}}X>{\hsize=0.99\hsize\linewidth=\hsize\raggedleft\arraybackslash\columncolor{judgeblue}}X>{\hsize=0.85\hsize\linewidth=\hsize\raggedleft\arraybackslash\columncolor{judgeblue}}X!{\hspace{3pt}}>{\hsize=0.95\hsize\linewidth=\hsize\raggedleft\arraybackslash\columncolor{judgegreen}}X>{\hsize=1.36\hsize\linewidth=\hsize\raggedleft\arraybackslash\columncolor{judgegreen}}X>{\hsize=0.85\hsize\linewidth=\hsize\raggedleft\arraybackslash\columncolor{judgegreen}}X>{\hsize=0.99\hsize\linewidth=\hsize\raggedleft\arraybackslash\columncolor{judgegreen}}X>{\hsize=0.85\hsize\linewidth=\hsize\raggedleft\arraybackslash\columncolor{judgegreen}}X!{\hspace{3pt}}>{\hsize=0.95\hsize\linewidth=\hsize\raggedleft\arraybackslash\columncolor{judgepeach}}X>{\hsize=1.36\hsize\linewidth=\hsize\raggedleft\arraybackslash\columncolor{judgepeach}}X>{\hsize=0.85\hsize\linewidth=\hsize\raggedleft\arraybackslash\columncolor{judgepeach}}X>{\hsize=0.99\hsize\linewidth=\hsize\raggedleft\arraybackslash\columncolor{judgepeach}}X>{\hsize=0.85\hsize\linewidth=\hsize\raggedleft\arraybackslash\columncolor{judgepeach}[\tabcolsep][0pt]}X@{}}
\toprule
 & \multicolumn{5}{c}{\cellcolor{judgeblue}GPT-5.6 Sol} & \multicolumn{5}{c}{\cellcolor{judgegreen}GPT-6.1 Sol} & \multicolumn{5}{c}{\cellcolor{judgepeach}Claude Opus 5.5} \\
Method & \shortstack{Control} & \shortstack{Appearance} & \shortstack{Quality} & \shortstack{Revisit} & \shortstack{Overall} & \shortstack{Control} & \shortstack{Appearance} & \shortstack{Quality} & \shortstack{Revisit} & \shortstack{Overall} & \shortstack{Control} & \shortstack{Appearance} & \shortstack{Quality} & \shortstack{Revisit} & \shortstack{Overall} \\
\midrule
Code World Model & 78.38 & 79.50 & 75.80 & \textbf{100.00} & 82.41 & 79.55 & 82.00 & 82.40 & \textbf{100.00} & 84.70 & 78.95 & 75.00 & 71.85 & 92.65 & 79.48 \\
Code Video Model & 64.75 & 78.00 & \textbf{82.20} & \textbf{100.00} & 77.94 & 63.40 & 85.50 & \textbf{88.20} & 94.23 & 78.95 & 73.30 & 82.50 & 75.45 & 93.33 & 79.58 \\
EdenLive & 88.70 & 88.00 & 80.15 & 91.18 & 87.35 & 90.63 & 91.00 & 85.45 & 92.65 & 90.07 & 83.88 & 81.00 & 75.85 & 89.71 & 82.86 \\
\modelname{} (ours) & \textbf{95.75} & \textbf{93.00} & 79.25 & \textbf{100.00} & \textbf{92.75} & \textbf{95.95} & \textbf{95.50} & 86.15 & \textbf{100.00} & \textbf{94.71} & \textbf{89.85} & \textbf{84.50} & \textbf{78.60} & \textbf{95.59} & \textbf{87.68} \\
\bottomrule
\end{tabularx}
\end{table*}

\begin{table*}[!htp]
\centering
\caption{\textbf{Quantitative comparison on Cloud Caf\'e (50 unseen test cases).} Higher is better, with best results (including ties) in \textbf{bold}.}
\label{tab:appendix-full-candy}
\scriptsize
\setlength{\tabcolsep}{0.7pt}
\renewcommand{\arraystretch}{1.22}
\definecolor{judgeblue}{RGB}{235,242,250}
\definecolor{judgegreen}{RGB}{235,246,239}
\definecolor{judgepeach}{RGB}{252,241,231}
\begin{tabularx}{\textwidth}{@{}p{67pt}@{\hspace{3pt}}>{\hsize=0.95\hsize\linewidth=\hsize\raggedleft\arraybackslash\columncolor{judgeblue}}X>{\hsize=1.36\hsize\linewidth=\hsize\raggedleft\arraybackslash\columncolor{judgeblue}}X>{\hsize=0.85\hsize\linewidth=\hsize\raggedleft\arraybackslash\columncolor{judgeblue}}X>{\hsize=0.99\hsize\linewidth=\hsize\raggedleft\arraybackslash\columncolor{judgeblue}}X>{\hsize=0.85\hsize\linewidth=\hsize\raggedleft\arraybackslash\columncolor{judgeblue}}X!{\hspace{3pt}}>{\hsize=0.95\hsize\linewidth=\hsize\raggedleft\arraybackslash\columncolor{judgegreen}}X>{\hsize=1.36\hsize\linewidth=\hsize\raggedleft\arraybackslash\columncolor{judgegreen}}X>{\hsize=0.85\hsize\linewidth=\hsize\raggedleft\arraybackslash\columncolor{judgegreen}}X>{\hsize=0.99\hsize\linewidth=\hsize\raggedleft\arraybackslash\columncolor{judgegreen}}X>{\hsize=0.85\hsize\linewidth=\hsize\raggedleft\arraybackslash\columncolor{judgegreen}}X!{\hspace{3pt}}>{\hsize=0.95\hsize\linewidth=\hsize\raggedleft\arraybackslash\columncolor{judgepeach}}X>{\hsize=1.36\hsize\linewidth=\hsize\raggedleft\arraybackslash\columncolor{judgepeach}}X>{\hsize=0.85\hsize\linewidth=\hsize\raggedleft\arraybackslash\columncolor{judgepeach}}X>{\hsize=0.99\hsize\linewidth=\hsize\raggedleft\arraybackslash\columncolor{judgepeach}}X>{\hsize=0.85\hsize\linewidth=\hsize\raggedleft\arraybackslash\columncolor{judgepeach}[\tabcolsep][0pt]}X@{}}
\toprule
 & \multicolumn{5}{c}{\cellcolor{judgeblue}GPT-5.6 Sol} & \multicolumn{5}{c}{\cellcolor{judgegreen}GPT-6.1 Sol} & \multicolumn{5}{c}{\cellcolor{judgepeach}Claude Opus 5.5} \\
Method & \shortstack{Control} & \shortstack{Appearance} & \shortstack{Quality} & \shortstack{Revisit} & \shortstack{Overall} & \shortstack{Control} & \shortstack{Appearance} & \shortstack{Quality} & \shortstack{Revisit} & \shortstack{Overall} & \shortstack{Control} & \shortstack{Appearance} & \shortstack{Quality} & \shortstack{Revisit} & \shortstack{Overall} \\
\midrule
Code World Model & 84.93 & \textbf{84.00} & 80.65 & 93.75 & 85.65 & 84.58 & 88.00 & \textbf{87.65} & 92.86 & 87.53 & 83.05 & \textbf{82.50} & \textbf{77.50} & \textbf{88.89} & \textbf{83.00} \\
Code Video Model & 81.20 & 78.50 & \textbf{83.00} & 87.50 & 82.28 & 74.45 & 83.00 & 86.15 & 91.67 & 81.94 & 83.13 & 82.00 & 77.10 & 81.25 & 81.32 \\
EdenLive & 87.83 & \textbf{84.00} & 78.45 & \textbf{100.00} & 87.62 & 90.38 & 91.50 & 81.85 & 89.29 & 88.68 & 79.78 & 77.50 & 71.70 & 83.33 & 78.42 \\
\modelname{} (ours) & \textbf{92.43} & 81.00 & 78.95 & \textbf{100.00} & \textbf{88.96} & \textbf{90.65} & \textbf{92.00} & 83.10 & \textbf{96.88} & \textbf{90.66} & \textbf{84.48} & 80.00 & 74.45 & 86.11 & 81.90 \\
\bottomrule
\end{tabularx}
\end{table*}

\begin{table*}[!htp]
\centering
\caption{\textbf{Quantitative comparison on Open Plan Living Area (50 unseen test cases).} Higher is better, with best results (including ties) in \textbf{bold}.}
\label{tab:appendix-full-living-room-02}
\scriptsize
\setlength{\tabcolsep}{0.7pt}
\renewcommand{\arraystretch}{1.22}
\definecolor{judgeblue}{RGB}{235,242,250}
\definecolor{judgegreen}{RGB}{235,246,239}
\definecolor{judgepeach}{RGB}{252,241,231}
\begin{tabularx}{\textwidth}{@{}p{67pt}@{\hspace{3pt}}>{\hsize=0.95\hsize\linewidth=\hsize\raggedleft\arraybackslash\columncolor{judgeblue}}X>{\hsize=1.36\hsize\linewidth=\hsize\raggedleft\arraybackslash\columncolor{judgeblue}}X>{\hsize=0.85\hsize\linewidth=\hsize\raggedleft\arraybackslash\columncolor{judgeblue}}X>{\hsize=0.99\hsize\linewidth=\hsize\raggedleft\arraybackslash\columncolor{judgeblue}}X>{\hsize=0.85\hsize\linewidth=\hsize\raggedleft\arraybackslash\columncolor{judgeblue}}X!{\hspace{3pt}}>{\hsize=0.95\hsize\linewidth=\hsize\raggedleft\arraybackslash\columncolor{judgegreen}}X>{\hsize=1.36\hsize\linewidth=\hsize\raggedleft\arraybackslash\columncolor{judgegreen}}X>{\hsize=0.85\hsize\linewidth=\hsize\raggedleft\arraybackslash\columncolor{judgegreen}}X>{\hsize=0.99\hsize\linewidth=\hsize\raggedleft\arraybackslash\columncolor{judgegreen}}X>{\hsize=0.85\hsize\linewidth=\hsize\raggedleft\arraybackslash\columncolor{judgegreen}}X!{\hspace{3pt}}>{\hsize=0.95\hsize\linewidth=\hsize\raggedleft\arraybackslash\columncolor{judgepeach}}X>{\hsize=1.36\hsize\linewidth=\hsize\raggedleft\arraybackslash\columncolor{judgepeach}}X>{\hsize=0.85\hsize\linewidth=\hsize\raggedleft\arraybackslash\columncolor{judgepeach}}X>{\hsize=0.99\hsize\linewidth=\hsize\raggedleft\arraybackslash\columncolor{judgepeach}}X>{\hsize=0.85\hsize\linewidth=\hsize\raggedleft\arraybackslash\columncolor{judgepeach}[\tabcolsep][0pt]}X@{}}
\toprule
 & \multicolumn{5}{c}{\cellcolor{judgeblue}GPT-5.6 Sol} & \multicolumn{5}{c}{\cellcolor{judgegreen}GPT-6.1 Sol} & \multicolumn{5}{c}{\cellcolor{judgepeach}Claude Opus 5.5} \\
Method & \shortstack{Control} & \shortstack{Appearance} & \shortstack{Quality} & \shortstack{Revisit} & \shortstack{Overall} & \shortstack{Control} & \shortstack{Appearance} & \shortstack{Quality} & \shortstack{Revisit} & \shortstack{Overall} & \shortstack{Control} & \shortstack{Appearance} & \shortstack{Quality} & \shortstack{Revisit} & \shortstack{Overall} \\
\midrule
Code World Model & 79.33 & 93.50 & 79.50 & \textbf{100.00} & 86.33 & 75.50 & 91.00 & 83.40 & \textbf{98.33} & 84.75 & 83.70 & 92.00 & 78.45 & \textbf{93.33} & 86.24 \\
Code Video Model & 68.93 & 89.50 & \textbf{85.65} & 97.73 & 82.15 & 61.05 & 89.00 & \textbf{87.70} & 97.73 & 79.31 & 80.38 & \textbf{93.00} & \textbf{82.75} & 91.07 & 85.51 \\
EdenLive & 82.75 & 89.50 & 79.10 & 88.33 & 84.49 & 80.43 & 90.50 & 83.45 & 79.69 & 82.90 & 84.50 & 87.50 & 77.40 & 92.19 & 85.22 \\
\modelname{} (ours) & \textbf{91.43} & \textbf{96.00} & 81.80 & 98.44 & \textbf{91.82} & \textbf{90.35} & \textbf{95.50} & 85.60 & 96.67 & \textbf{91.69} & \textbf{85.80} & 91.00 & 78.10 & 92.19 & \textbf{86.58} \\
\bottomrule
\end{tabularx}
\end{table*}

\subsection{Qualitative Comparisons}
\label{sec:appendix:qualitative}

\begin{figure*}[tp]
    \centering
    \includegraphics[width=\textwidth]{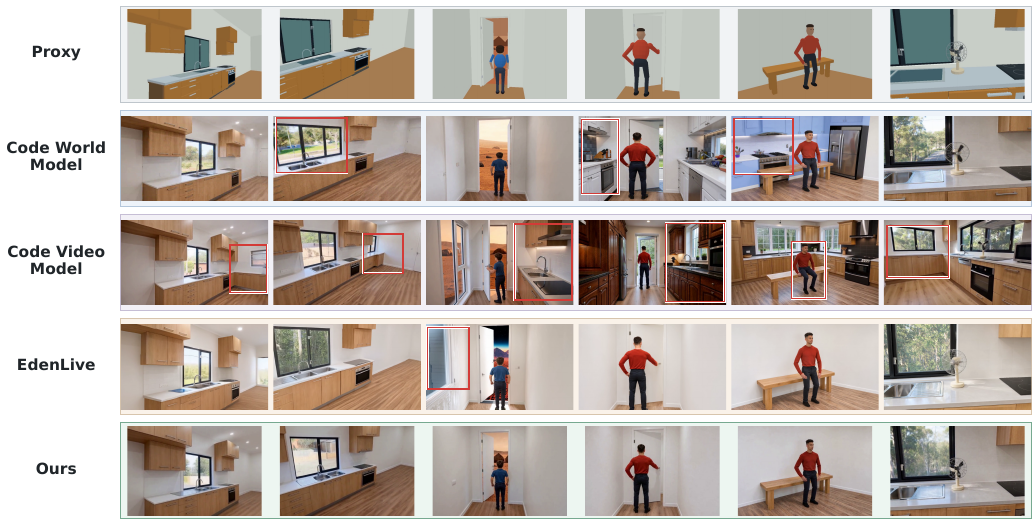}
    \caption{\textbf{Additional qualitative comparisons in Sunlit Kitchen.} Six unseen test cases span camera exploration, cabinet/door articulation, human sitting and standing, and appliance control at matched task progress. Red boxes highlight hallucinated fixtures, layout shifts, or material drift in baselines, while green boxes mark corresponding regions in \modelname{}.}
    \label{fig:appendix-kitchen}
\end{figure*}

\begin{figure*}[tp]
    \centering
    \includegraphics[width=\textwidth]{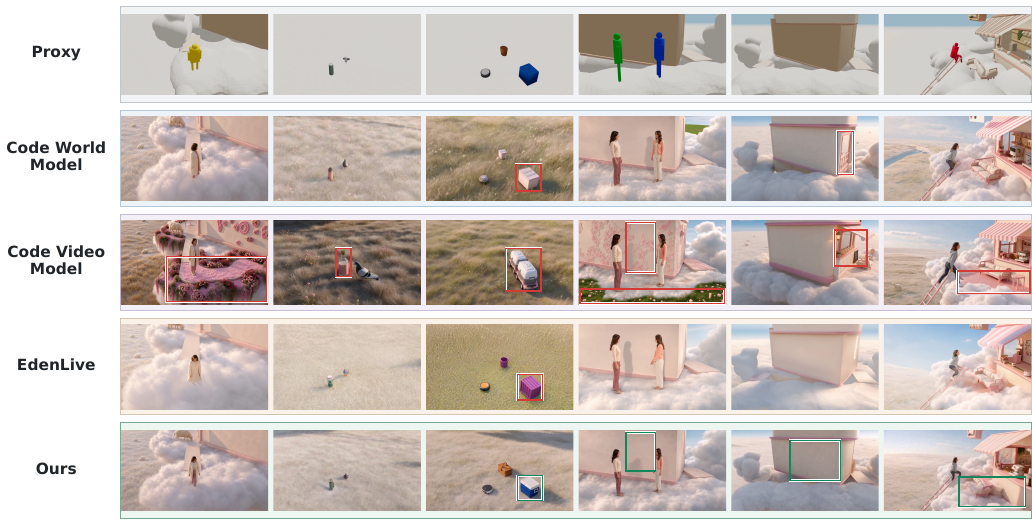}
    \caption{\textbf{Additional qualitative comparisons in Cloud Caf\'e.} Six unseen test cases cover terrace traversal, object manipulation, multi-visitor interactions, and ladder climbing. Red boxes mark terrestrial background hallucinations, mutated containers, and spurious architectural structures in baselines, whereas \modelname{} (green boxes) preserves the cloudscape setting and object states.}
    \label{fig:appendix-candy}
\end{figure*}

\begin{figure*}[tp]
    \centering
    \includegraphics[width=\textwidth]{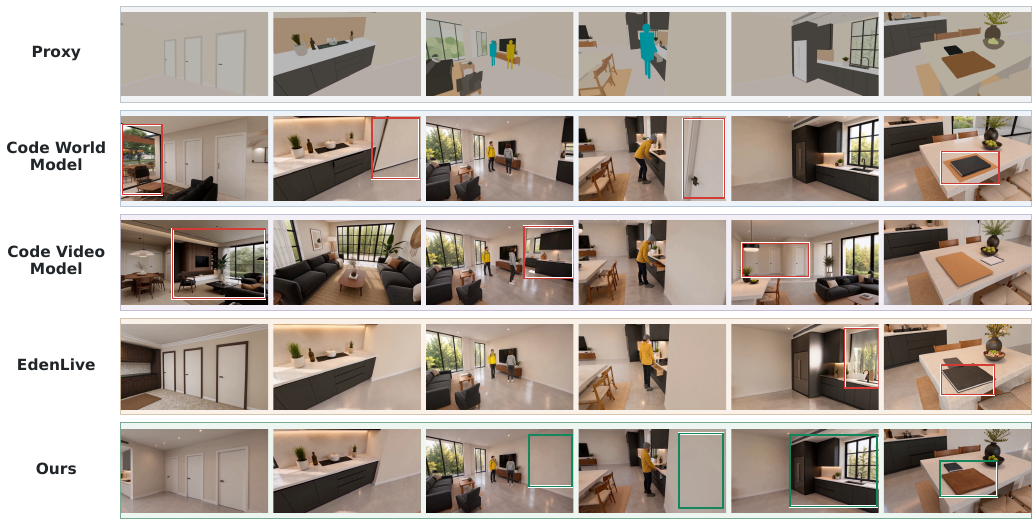}
    \caption{\textbf{Additional qualitative comparisons in Open Plan Living Area.} Six unseen test cases evaluate interior navigation, cabinet and drawer articulation, human avoidance, and tabletop sliding. Red boxes indicate invented wall openings, altered cabinetry, and object appearance drift in baselines, while green boxes highlight faithful structural and state preservation in \modelname{}.}
    \label{fig:appendix-living-room-02}
\end{figure*}

\cref{fig:appendix-kitchen,fig:appendix-candy,fig:appendix-living-room-02} extend \cref{fig:main-comparison} with 18 unseen test cases (six per world) at matched task progress beneath the shared RGB proxy. Red boxes mark visible deviations in baseline outputs, and green boxes mark corresponding regions in \modelname{}.

These examples illustrate why plausible frame-level details can still degrade \emph{Control Fidelity} or \emph{Appearance Fidelity}. Without world-specific renderer adaptation, baseline models often fall back on generic priors when revealing new views or executing interactions, hallucinating kitchen fixtures in plain corridors (\cref{fig:appendix-kitchen}), replacing cloud surroundings with terrestrial lawns and extra doors (\cref{fig:appendix-candy}), or introducing unintended openings and altered furniture (\cref{fig:appendix-living-room-02}). \modelname{} more faithfully preserves the intended layouts, materials, and object states.

\section{Limitations and Future Work}

Despite strong gains in control fidelity and world consistency, our framework has two main limitations. First, because the MiniMax-H3 backbone is a distilled generator, fine-tuning LoRA adapters inevitably introduces a slight degradation in visual quality. Second, running the full agent harness and LoRA adaptation independently for every world ensures faithful rendering but incurs nontrivial GPU compute and token costs. In future work, we plan to compose or merge these world-specific LoRA adapters into a unified multi-world renderer, amortizing adaptation overhead across environments while preserving controllable visual realization.

\end{document}